\documentclass[11pt,letterpaper]{article}
\usepackage[margin=1in]{geometry}
\usepackage[T1]{fontenc}

\usepackage{newtxtext,newtxmath}
\usepackage{amsmath,booktabs,array,graphicx,xcolor}
\usepackage[font=small,labelfont=bf]{caption}
\usepackage{microtype}

\newcommand{\method}{Auto-6DPose}
\author{\begin{minipage}{0.90\textwidth}\centering\normalsize
  \begin{tabular*}{\linewidth}{@{\extracolsep{\fill}}ccc@{}}
\large Shouzhi Zhao$^{1,2}$ & \large Cong Wang$^{2}$ & \large Haoqiang Fan$^{1,*}$\\[2pt]
\small\texttt{zhaoshouzhi@dexmal.com} &
\small\texttt{wangcong@gsm.pku.edu.cn} &
\small\texttt{fhq@dexmal.com}
\end{tabular*}\\[5pt]
$^{1}$Dexmal \qquad $^{2}$Guanghua School of Management, Peking University\\[2pt]
{\small $^*$Corresponding author.}%
\providecommand{\projectlink}[1]{\\[3pt]\small\texttt{#1}}%
\projectlink{https://github.com/ShouzhiZhao/Auto-6DPose}

\end{minipage}}
\date{\vspace{-1.6em}}
\makeatletter
\patchcmd{\@maketitle}{\vskip 2em}{\vskip -1.5em}{}{}
\makeatother
\newcommand{\teaserwidth}{0.82\linewidth}

\ifdefined
\fi
\title{Auto-6DPose: Zero-Shot Object Pose Estimation\\ across Views and Modalities}
\renewcommand{\teaserwidth}{0.70\linewidth}
\newcommand{\projectlink}[1]{\gdef\projecturl{\texttt{#1}}}
\makeatletter
\newcommand{\contributionspacing}{%
  \appto\@listi{\topsep 2pt\itemsep 2pt\parsep 0pt}}
\makeatother
\newcommand{\pairedTables}[2]{\begin{table}[!ht]#1#2\end{table}}
\newcommand{\compactparagraph}{\looseness=-1\relax}
\begin{document}
\maketitle
\begin{abstract}
Zero-shot 6D object pose estimation is commonly split across separate
systems tailored to RGB or RGB-D sensing, fixed camera setups, and
low-resolution crops. Beyond this fragmentation lies a core
correspondence trade-off: focusing search on top local peaks enables
subpixel localization, yet discards weaker matches that are the only
ones globally consistent in 3D under clutter or occlusion. We present
\method{}, a single 853M-parameter estimator that handles RGB,
grayscale, and RGB-D inputs, operates from one view to eight calibrated
views or unregistered static scenes, and natively supports crop sizes
from $256\times256$ to $1024\times1024$ without object-specific
training. Over the same bidirectional 2D--3D correspondences, a
dual-branch 128-slot search pairs 64 learned peak queries with 64
geometric groups sampled from the unpruned coarse distributions,
followed by render-and-refine verification and gated alignment. Trained
on over one million procedural CAD models and real scenes, \method{}
sets a new state of the art on all four BOP-Classic-Core leaderboards,
reaching 92.2\% AP and 89.4\% AR on RGB-D and 80.1\% AP and 78.1\% AR on
RGB. It likewise ranks first under default detections and transfers
zero-shot to BOP-Industrial RGB-D at 81.4\% AP. Our implementation is
available~at~\projecturl.
\end{abstract}
\par\medskip\noindent\begin{minipage}{\linewidth}
\centering
\begin{minipage}{\teaserwidth}
\includegraphics[width=\linewidth]{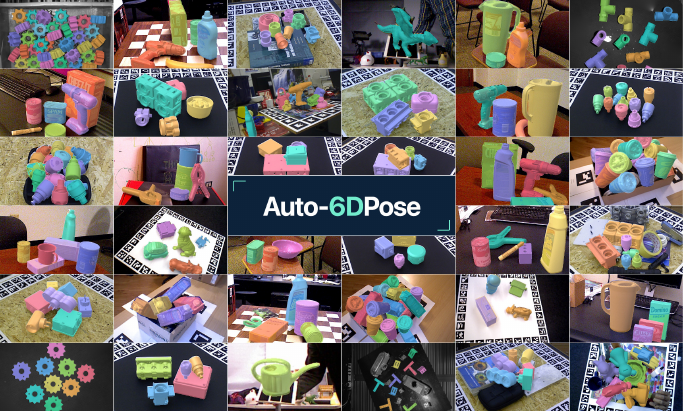}%
\end{minipage}
\captionof{figure}{\textbf{Zero-shot pose predictions on ten BOP datasets.}
Colored meshes show the CAD models projected at the poses estimated by \method{}.}
\end{minipage}\par

\clearpage
\section{Introduction}
Estimating the 6D pose of an unseen object from its metric CAD model is
a basic requirement for robotic grasping, bin picking, and industrial
inspection. Real deployments, though, vary widely in how scenes are
sensed. Some workstations provide a single monocular RGB
camera or a monochrome industrial sensor; others use RGB-D cameras,
calibrated multi-view rigs, or multiple uncalibrated views of a static
scene. Object scales vary just as much, from small cluttered parts to
close-up views where fine geometric details are clearly resolved. Yet
most zero-shot pose estimators remain specialized to one slice of this
problem, assuming a fixed modality, a fixed number of views, or a single
low input resolution.

Beneath these engineering divisions lies a central modeling challenge:
correspondence ambiguity under occlusion, clutter, and near-symmetry.
Consider a camera looking into a bin where only the rim of a can and a
small piece of its label are visible. Higher image resolution helps
localize the rim, but many points along the CAD model still resemble the
same circular arc. The fragment of the label may be the only cue that
fixes the can's orientation, provided the estimator keeps that match
alive long enough to check whether it agrees rigidly with the rim.
Focusing search strictly around the highest-scoring local peaks makes
subpixel refinement affordable, yet risks discarding weak matches that
are globally consistent. Searching over dense coarse scores preserves
those alternatives, but lacks subpixel accuracy on its own.

\begin{figure}[h]
\centering
\includegraphics[width=\linewidth]{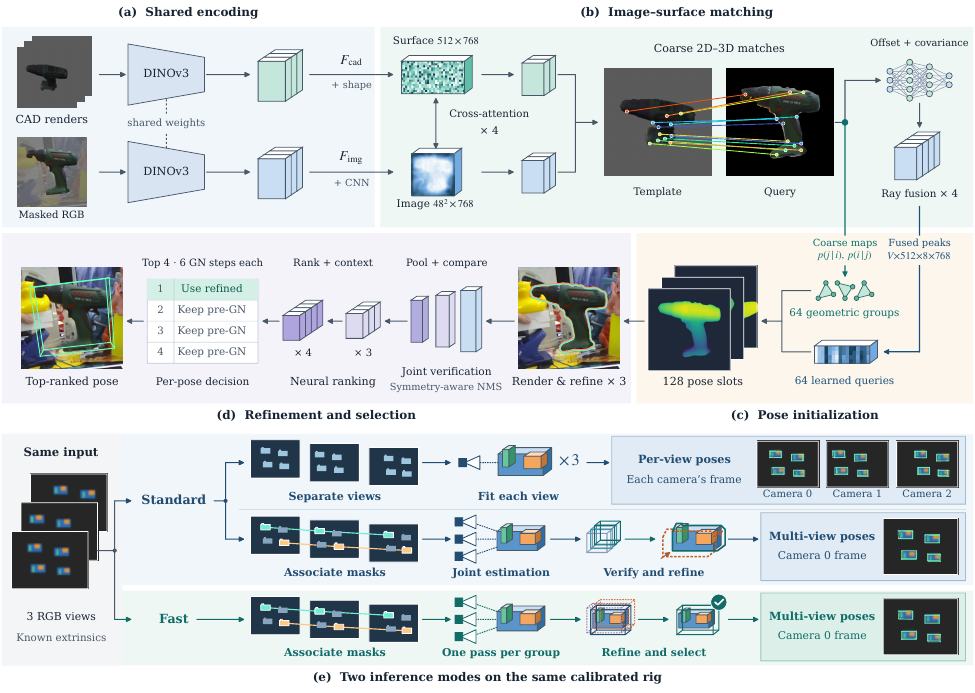}
\captionsetup{font=small}
\caption{\textbf{From matches to poses.} (a)--(d) On the LINEMOD drill
($384\times384$ RGB-D), lines link projected anchors to coarse grid cells.
Learned queries read fused peaks, while geometric groups sample coarse
distributions. Only the top pose accepts its final update.
(e) Both modes report poses in camera 0 for three calibrated RGB views.
Standard also returns per-camera estimates. Mask links are schematic.}
\label{fig:model}
\end{figure}

We address both the system fragmentation and this correspondence
trade-off with \method{}, a unified 853M-parameter zero-shot 6D pose
estimator (Fig.~\ref{fig:model}). Given a CAD mesh, camera intrinsics,
and visible instance masks, one checkpoint handles RGB, grayscale, and
RGB-D inputs (including rigs where only some cameras have depth), scales
from a single view to eight calibrated views or unregistered static
scenes, and natively supports five crop sizes ($256, 384, 512, 768$, and
$1024$ pixels per side). Because fine search is confined around coarse
peaks, higher resolutions preserve finer image detail without increasing
the number of downstream pose hypotheses.

Inside the network, a shared DINOv3 ViT-L/16 encoder and convolutional
sensor pyramid extract camera-aware image features, while the CAD mesh
is encoded into a single 3D surface representation shared by all views.
Four rounds of bidirectional attention first align surface anchors with
image regions within each view, after which refined peaks are verified
across views. Rather than committing to a single proposal strategy,
\method{} splits a 128-slot budget evenly between two searches over the
same correspondences: 64 learned queries combine refined subpixel peaks,
and 64 geometric groups sample the full coarse distribution to cluster
matches whose pairwise 3D distances agree with the mesh. After three
render-and-refine rounds, joint verification filters infeasible
candidates, suppresses symmetry-equivalent duplicates, and ranks the
survivors, with up to four top-ranked poses undergoing gated
Gauss--Newton alignment. At deployment, the same weights run either in Standard mode for highest
accuracy (including scene registration and cross-view recovery) or in
Fast mode for lower latency on single images and calibrated rigs.

On the official BOP unseen-object benchmarks~\cite{bop}, \method{} sets
a new state of the art across modalities and tasks. On BOP-Classic-Core
with multi-detector 2D proposals, our multi-view system ranks first on
all four leaderboards, reaching 92.2\% AP and 89.4\% AR on RGB-D and
80.1\% AP and 78.1\% AR on RGB. On RGB detection it improves on the
strongest prior entry by 7.9 AP points and places three configurations
at the top of the table; even our single-view models (87.2\% AP on RGB-D
and 72.3\% AP on RGB) outperform every prior single-view method in their
respective modalities. When restricted to the benchmark's default
CNOS-FastSAM masks, \method{} still leads both modalities with 88.5\% AP
and 86.4\% AR on RGB-D (+3.6 AP and +2.7 AR over the nearest default
baseline) and 72.6\% AP and 72.4\% AR on RGB. Without any retraining on
industrial data, the same checkpoint transfers zero-shot to BOP-Industrial
RGB-D and ranks second overall at 81.4\% mean AP.

Controlled ablations confirm the role of each component. On IC-BIN
RGB-D, 132 targets are recovered only by the learned queries and 172
only by geometric grouping (Fig.~\ref{fig:complement}), and varying the
generation-time slot split reveals complementary modality strengths
(learned queries on RGB, geometric grouping on RGB-D). With a single
fixed detector, full-scene multi-view inference raises AP by 4.45 to
22.57 points without test ground-truth extrinsics, and on
high-resolution scenes increasing the crop side from 384 to 768 pixels
cuts single-view RGB median MSSD by 50.3\%.

Our contributions are threefold:
\begingroup\contributionspacing
\begin{itemize}
\item We introduce a unified 853M-parameter zero-shot 6D pose estimator
that supports RGB, grayscale, and RGB-D inputs, 1--8 calibrated views or
unregistered static scenes, and five native crop resolutions up to
$1024\times1024$ within a single checkpoint.
\item We develop a dual-branch 128-slot pose search that pairs subpixel
correspondence refinement with geometric grouping over unpruned coarse
distributions, preserving complementary hypotheses across modalities
under occlusion and clutter.
\item We achieve state-of-the-art performance across all four
BOP-Classic-Core leaderboards (under both multi-detector and default
masks) alongside strong zero-shot transfer to BOP-Industrial, backed by
controlled factorizations of views, detectors, monocular depth, crop
resolution, and downstream selection bottlenecks.
\end{itemize}
\endgroup

\section{Related Work}
Zero-shot 6D pose estimators differ in how they represent geometric
ambiguity—whether through 2D pixel votes, dense 3D surface
correspondences, or global $\mathrm{SE}(3)$ hypotheses—and in how they
incorporate depth, iterative refinement, and multiple views.

\subsection{Correspondence and Template Matching}
Early instance-specific methods either regressed 3D orientation and
center depth directly (PoseCNN~\cite{posecnn}) or accumulated pixel-wise
votes for object keypoints so visible regions could locate occluded
landmarks before fitting a rigid pose (PVNet~\cite{pvnet}). To move
beyond known objects, zero-shot estimators define landmarks on the fly
from rendered CAD views or learned surface features. GigaPose~\cite{giga}
recovers pose from a retrieved template and a single patch match,
FoundPose~\cite{found} matches pretrained foundation-model patch
features to 3D surface points, and Co-op~\cite{coop} predicts patch
assignments and local offsets prior to probabilistic flow refinement.

Template retrieval and dense surface matching preserve different sets of
candidates. Metric6D (BOP entry 2077) retrieves coarse rotations from
600 templates and refines up to twelve poses per instance, while
SurfEmb~\cite{surf} models a continuous surface distribution for each
pixel. \method{} models both directions simultaneously between 3D
surface anchors and 2D image cells. This lets learned queries operate on
refined subpixel peaks while a geometric branch returns to the unpruned
coarse distribution to recover distance-consistent match groups.

When depth is available, pairwise 3D geometry directly constrains
partial point-cloud registration~\cite{geo} and coarse-to-fine CAD
alignment~\cite{sam}. On repeated or symmetric shapes, appearance helps
disambiguate locally similar geometry, either through learned
cross-modal features~\cite{matchu} or frozen vision and geometric
descriptors~\cite{freeze}. Recent work also varies the input contract:
the 3PT family~\cite{threept,threeptv2} unifies detection, segmentation,
and pose estimation from 3D prompts, and ConceptPose~\cite{concept}
estimates relative pose between RGB-D observations. Given visible masks
and candidate CAD identities, \method{} recovers metric poses across
RGB, grayscale, and RGB-D using one shared network rather than separate
modality-specific models.

\subsection{Refinement, Generative Search, and Multi-View Fusion}
Another line of work samples complete rigid poses directly rather than
grouping correspondences. GenPose~\cite{gen} models category-level pose
distributions from partial point clouds; for unseen objects,
RayPose~\cite{raypose} aligns template and query rays through diffusion,
and UF0-6D~\cite{uflow} learns a conditional flow on $\mathrm{SE}(3)$.
Building proposals from correspondences instead lets us inspect how
learned and geometric generators complement each other before ranking
(Section~\ref{sec:branches}).

Once candidate poses are available, rendering exposes global silhouette,
contour, and depth errors that sparse matches can miss. DeepIM~\cite{deepim}
introduced iterative render-and-compare updates, and MegaPose~\cite{mega}
and FoundationPose~\cite{fp} extended this idea to novel objects.
WAPR~\cite{wapr} trains with rotation errors up to $90^\circ$ to widen
the basin of convergence, while CIPE-6D++ (BOP entry 1974) combines WAPR
and FoundationPose across detector proposals in single RGB-D frames.
\method{} embeds three render-and-refine rounds inside a 128-hypothesis
pass, followed by symmetry-aware neural ranking and a guarded
Gauss--Newton stage that rejects updates pulled off target by occluders.

Finally, multiple views resolve ambiguities that no single image can
observe. CosyPose~\cite{cosy} jointly optimizes camera and object poses
from per-view predictions, and PoseLoop-Zero-MV (BOP entry 2115)
registers views via shared objects before clustering hypotheses in a
common frame. When camera calibration is known, AlignPose~\cite{alignpose}
refines a pose against multi-view features. \method{} uses calibration
earlier, during correspondence matching, so a second view can support a
candidate pixel via triangulation or depth reprojection even when that
view alone lacks enough matches to estimate a pose.

\section{Method}
Given a metric CAD mesh of diameter $D$ and visible masks of an object
instance in $V$ calibrated views, our goal is to estimate the rigid
transform $T\in\mathrm{SE}(3)$ from object coordinates to the first
(reference) camera. Let $C_v$ denote the rigid transform from the
reference camera to camera $v$ (with $C_1=I$) and $K_v$ its intrinsic
matrix. A surface point $X_i$ in homogeneous coordinates $\bar X_i$
projects into view $v$ as
\begin{equation}
 u_{vi}(T)=\pi\bigl(K_v[I\mid 0]C_v T \bar X_i\bigr),\qquad
 \pi(x,y,z)=(x/z,y/z).
\end{equation}
Because occlusion, symmetry, and missing depth can make individual
pixel-to-surface matches ambiguous, we avoid hard early decisions and
instead carry structured uncertainty from feature extraction through
pose verification.

A single forward pass of \method{} proceeds in four stages
(Fig.~\ref{fig:model}). First, a multi-modal, multi-resolution front end
encodes RGB, grayscale, or RGB-D crops up to $1024\times1024$ alongside a
view-shared 3D CAD surface representation
(Sections~\ref{sec:encoding}--\ref{sec:cad-rep}). Second, bidirectional
matching aligns 512 surface anchors with image tokens and checks
cross-view ray and depth consistency
(Sections~\ref{sec:matching}--\ref{sec:cross-view}). Third, learned
queries and geometric grouping jointly construct 128 pose hypotheses
from the same correspondence space (Section~\ref{sec:dual-branch}).
Fourth, iterative render-and-refine updates, symmetry-aware neural
ranking, and guarded Gauss--Newton alignment produce the final pose and
confidence (Section~\ref{sec:verify}). Around this network, a unified
multi-view engine associates repeated instances across 2--8 cameras,
registers uncalibrated static scenes, and switches between Standard and
Fast modes (Section~\ref{sec:scene-engine}).

\subsection{Multi-Modal, Multi-Resolution Image Encoding}
\label{sec:encoding}
To handle arbitrary cameras, object scales, and image resolutions with
one model, we separate the image sampling grid from physical camera
geometry. Given a visible mask with bounding box width $w$ and height
$h$, we crop a square of side $1.35\max(w,h)$ centered on the box and
resample it onto an $S\times S$ grid via an affine transform $A_v$.
Updating the camera intrinsics to $K'_v=A_vK_v$ preserves the exact 3D
viewing ray at every sampled pixel, even when occlusion shifts the mask
center away from the object centroid.

\begin{figure}[!ht]
\centering
\captionsetup{font=small,skip=5pt}
\includegraphics[width=\linewidth]{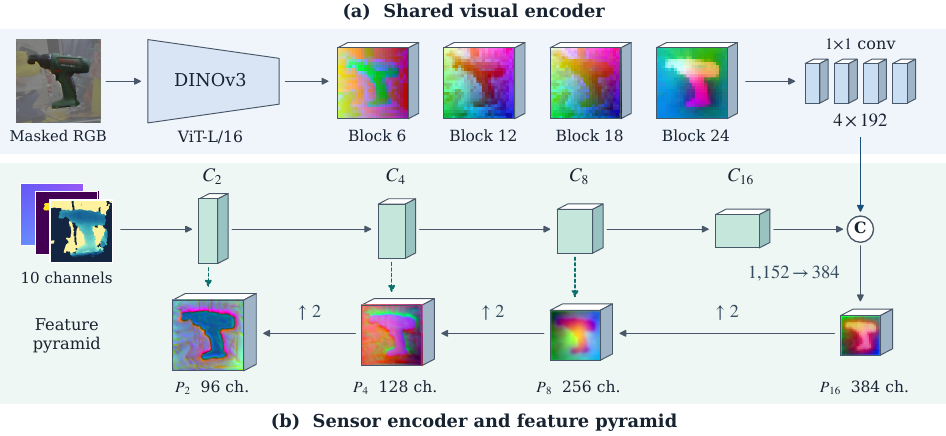}
\caption{\textbf{Image features on the LINEMOD drill.} (a) Four DINOv3
layers supply patch descriptors. (b) We concatenate their projections
with $C_{16}$ and fuse finer CNN features through skip connections
(dashed). We visualize each feature map using its first three principal
components as RGB channels. Figures~\ref{fig:pyramid}--\ref{fig:proposals}
follow the same $384\times384$ RGB-D crop.}
\label{fig:pyramid}
\end{figure}

Because a single vision-transformer patch can straddle thin edges or
fine surface markings, we pair a pretrained DINOv3 ViT-L/16
backbone~\cite{dino} for global context with a convolutional sensor
pyramid for sub-patch localization (Fig.~\ref{fig:pyramid}). Coarse
matching compares 512 surface anchors against $(S/8)^2$ image tokens per
view, so doubling $S$ quadruples the coarse score grid. By restricting
fine subpixel refinement to neighborhoods of the coarse peaks, the
network natively supports five crop resolutions
($S\in\{256,384,512,768,1024\}$) while keeping the downstream budget
fixed at 128 pose hypotheses.

To support RGB, grayscale, and RGB-D inputs without switching network
branches, the sensor encoder receives explicit geometric channels
alongside image appearance (replicating grayscale intensities across
three channels). Every pixel carries its unit 3D camera ray and, when
depth is measured, its depth offset from the foreground median
normalized by object diameter $D$. Normalizing relative to the median
keeps local surface relief consistent across distances while leaving raw
metric depth intact for rigid fitting. A validity channel separates
missing measurements from pixels at the median; for RGB or grayscale
inputs, both depth and validity channels are simply set to zero.

Multi-layer features from four DINOv3 blocks fuse with sensor features
at $P_{16}$ and merge progressively through convolutional skip
connections to form $P_8$, $P_4$, and $P_2$. Projecting $P_{16}$ from
384 to 768 channels, propagating global context through three
transformer blocks, and adding the bilinearly upsampled result to $P_8$
(projected from 256 to 768 channels) yields the stride-eight image
descriptors (Appendix~\ref{app:encoder}).

\subsection{Silhouette-Guided Monocular Range Estimation}
\label{sec:mono}
Measured depth immediately locates foreground pixels in 3D, whereas an
RGB or grayscale pixel specifies only a viewing ray. Even without depth,
geometric grouping benefits from a rough depth range to prune
implausible point pairs, and the known CAD diameter $D$ supplies a
natural starting point.

\begin{figure}[!ht]
\centering
\captionsetup{font=small,skip=5pt}
\includegraphics[width=\linewidth]{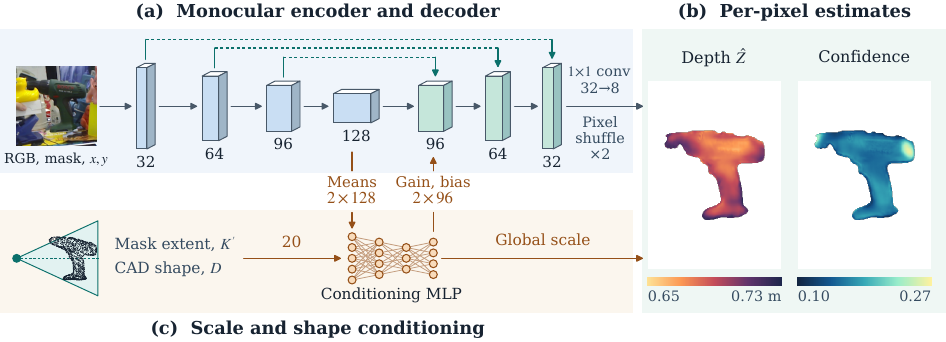}
\caption{\textbf{Monocular depth and confidence.} The encoder (a) sends
two 128-dimensional means, one over the crop and one over the mask, to
the MLP (c). It returns 96 gains and 96 biases to the stride-eight decoder
and predicts a global scale for depth only. Panel (b) shows depth and confidence.}
\label{fig:mono}
\end{figure}

From the eigenvalues $\lambda_1\geq\lambda_2$ of the foreground mask's
2D covariance in normalized camera coordinates, we estimate the
apparent angular diameter as $\sqrt{12\lambda_1+4\lambda_2}$, which is
exact for both a uniform disk and a thin uniform line segment. Dividing
$D$ by this bounded apparent diameter gives an initial range $Z_0$.
Because occlusion can shrink the visible silhouette and bias $Z_0$
upward, a lightweight monocular branch (Fig.~\ref{fig:mono}) fuses
image appearance with CAD statistics to refine the global scale and
predict local relief with per-pixel confidence. Where measured depth is
missing, these predictions enrich peak features, guide geometric
grouping, and (when no active view has sufficient depth) initialize
learned query translations, while rigid fitting itself relies strictly
on calibrated ray constraints at pixels without measured depth.

\subsection{View-Shared CAD Surface Representation}
\label{sec:cad-rep}
The same part of an object can appear in profile in one camera and
end-on in another. Rather than encoding independent per-view templates,
we anchor all cameras to one view-shared 3D surface representation of
the CAD mesh, equipping each surface point with both local 3D geometry
and appearance aggregated from visible viewpoints.

We sample 4,096 points across the CAD surface, favoring broad faces and
sharp edges, and encode each point's local neighborhood from the
relative positions and normals of its 16 nearest neighbors. Retaining
normal orientation keeps opposite faces of a thin wall distinct despite
their small spatial separation. Six sparse surface attention blocks then
propagate geometric context across the mesh.

\begin{figure}[!ht]
\centering
\captionsetup{font=small,skip=5pt}
\includegraphics[width=\linewidth]{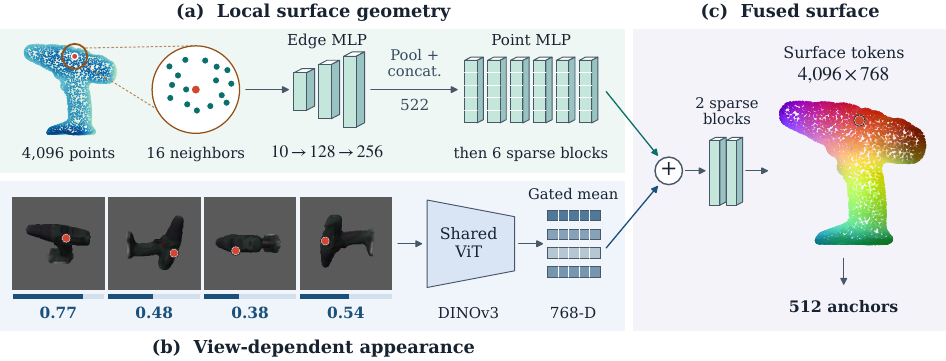}
\caption{\textbf{Encoding a surface point.} (a) The red point and its
16 nearest neighbors. (b) Four of the twelve templates see this point.
Bars show the learned gate values before averaging. (c) The first three
principal components of the fused descriptors color the point cloud.}
\label{fig:cadencoder}
\end{figure}

To attach visual semantics for unseen objects, we render twelve
templates from the vertices of an icosahedron and encode them with the
same DINOv3 backbone used for the observation. Each surface point
aggregates features only from templates where it is visible
(Fig.~\ref{fig:cadencoder}). Let $\mathcal V_i$ be the templates whose
depth buffers agree with the projected depth of point $X_i$ within
$0.012D$. Sampling the template descriptor $f_{ji}$ bilinearly and
rotating the normal $n_i$ into template camera $j$, a learned scalar
gate weights each view by appearance and viewing angle:
\begin{equation}
 a_i=\frac{\sum_{j\in\mathcal V_i} f_{ji}\,
 \sigma(g([f_{ji},R_j n_i]))}{\max(1,|\mathcal V_i|)}.
\end{equation}
Dividing by $|\mathcal V_i|$ preserves the gate's ability to downweight
unreliable evidence even when only one template sees the point. Adding
$a_i$ to the shape descriptor and applying two sparse attention blocks
completes the surface encoding, from which 512 anchors index
correspondences across every view.

\subsection{Bidirectional 2D--3D Correspondence Matching}
\label{sec:matching}
Under clutter or symmetry, ambiguity runs in both directions: one image
pixel may match many surface points, and one surface point may resemble
several image regions. We model both directions over one shared affinity
matrix while reserving explicit unmatched probability mass for occlusion
and background clutter.

Four rounds of bidirectional cross-attention first exchange context
between the 512 surface anchors and the stride-eight image grid, using
learned gates to regulate updates in both streams, followed by shifted
window attention on the image and sparse attention across the surface.
Let $s_{ij}$ be the scaled dot product between anchor $i$ and valid
foreground cell $j$ in one view, with $N$ foreground cells and $A=512$
anchors. Given learned unmatched logits $b_i$ and $c_j$, we compute
forward and reverse conditional distributions:
\begin{equation}
 p(j\mid i)=\frac{e^{s_{ij}}}{N e^{b_i}+\sum_{k=1}^{N}e^{s_{ik}}},
 \qquad
 p(i\mid j)=\frac{e^{s_{ij}}}{A e^{c_j}+\sum_{k=1}^{A}e^{s_{kj}}}.
\end{equation}
The factors $N$ and $A$ keep the unmatched probability unchanged if all
candidate alternatives are duplicated.

We keep the full coarse distributions intact for geometric grouping. For
the learned branch, a coarse-to-fine peak search progressively localizes
up to eight candidate locations per anchor across the $P_8$, $P_4$, and
$P_2$ pyramid levels, predicting a subpixel offset bounded within its
pixel and a local covariance. Multi-level features and local geometric
attributes are then exchanged across competing peaks of each anchor and
propagated across the CAD surface to refine peak descriptors and scores
(Appendix~\ref{app:encoder}).

\subsection{Cross-View Geometric Consistency}
\label{sec:cross-view}
When multiple calibrated cameras observe the same object, a locally
plausible match in one image may project into empty space or contradict
measured depth in another. We check this before pose fitting by
comparing candidate peaks for the same anchor across views. For each directed pair of views, we back-project the source peak with
measured depth when available, or triangulate the two rays whenever
parallax and positive ranges permit, and reproject the resulting 3D
point into the target view.

Reprojection residuals and, when destination depth is present, signed
depth residuals define pairwise geometric compatibility costs. Because a
projected surface point behind the observed depth may simply be occluded
whereas one in front violates observed free space, we apply an
asymmetric depth penalty that tolerates occlusion more leniently than
free-space violations. These geometric costs bias cross-view attention
over each anchor's candidate rays, and propagating the pooled result
over the CAD surface lets multi-view agreement at one surface region
reinforce consistent matches on its neighbors (Appendix~\ref{app:encoder}).

\subsection{Dual-Branch 128-Slot Pose Proposal Generation}
\label{sec:dual-branch}
\begin{figure}[!ht]
\centering
\captionsetup{font=small,skip=5pt}
\includegraphics[width=\linewidth]{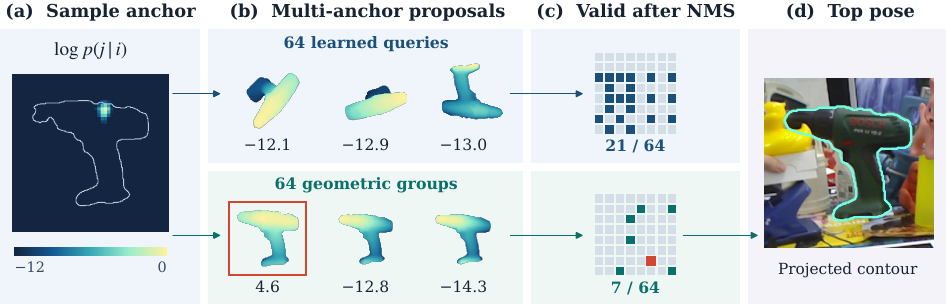}
\caption{\textbf{From matches to pose.} (a) Coarse log probabilities for
one of the anchors, the point shown in Fig.~\ref{fig:cadencoder}.
(b) Initial depth renderings of the three highest-ranked slots per
branch, labeled by final ranking logit. (c) Gray marks invalid or
suppressed slots and red marks this example's winner. (d) Its final contour.}
\label{fig:proposals}
\end{figure}

Refined peak descriptors are accurate when distinctive landmarks survive
peak selection, whereas the unpruned coarse distributions preserve weak
matches that only become clear through global 3D consistency. \method{}
combines both perspectives by allocating 64 pose slots to a learned
query branch and 64 to a geometric grouping branch, submitting all 128
hypotheses to the same verifier. In the drill example of
Fig.~\ref{fig:proposals}, 21 learned proposals and seven geometric
proposals survive verification and suppression, yet the winning pose
comes from the geometric branch.

Let $c$ be the centroid of the sampled CAD points. Both branches solve
for the centered translation $u=Rc+t$ using centered coordinates
$x_i=X_i-c$, then recover $t=u-Rc$ in the original CAD frame.

\paragraph{Learned query branch.}
Each of the 64 learned queries predicts a seed pose and an assignment
descriptor, allowing different queries to match the same surface anchor
to different peaks under alternative global interpretations of the
object. Query $h$ scores peak $k$ of anchor $i$ in view $v$ as
\begin{equation}
 s_{hvik}=10\,\widehat q_h^\top\widehat f_{vik}+\ell_{vik},
 \qquad s_{hvi\varnothing}=b_{vi}.
\end{equation}
where $q_h$ is the 256-dimensional assignment descriptor and $f_{vik}$
is the elementwise mean of three 256-channel slices of the fused
768-channel peak token. Hats denote unit normalization, $\ell$ is
clipped match quality, and the null logit is fixed at $b_{vi}=0$.
We mask invalid peaks before normalizing over peaks and the null
outcome. To cover large orientation ambiguities, the queries are split
into four groups of sixteen—one in the base CAD frame and three rotated
by half turns $2aa^\top-I$ around the CAD principal axes $a$. Within
each group, subsets of slots retain the learned seed, fit calibrated
bearings via direct linear transform or perspective refinement, or
perform metric 3D registration, updating ray-based match selections from
coarse to fine pixel radii (Appendix~\ref{app:encoder}).

\paragraph{Geometric grouping branch.}
Rather than relying on pruned peaks, the geometric branch samples
candidate surface anchors from the unpruned coarse distributions at
foreground cells, running four sampling phases over ordered eligible
cells that combine reverse-probability selection with broader
bidirectional exploration. For two candidate matches with
diameter-normalized CAD distance $d_x$ and scene distance $d_y$,
pairwise distance compatibility is
\begin{equation}
 w=\frac{(1-e^{-12d_x})(1-e^{-12d_y})}
 {1+((d_x-d_y)/\tau)^2},\qquad
 \tau=\begin{cases}0.028&\text{both depths measured},\\
 0.115&\text{otherwise}.\end{cases}
\end{equation}
where the numerator discounts closely spaced pairs and surface normals
are additionally compared in the broad search when available. Iterative support propagation
and greedy suppression extract 64 diverse match groups. Each group is
solved by weighted Procrustes alignment when depth support is well
conditioned, or by calibrated bearing fitting otherwise. On mixed-depth
rigs where some cameras lack reliable depth, a reserved subset of
geometric slots runs a bearing-only grouping pass so depth-sparse views
still contribute to pose initialization (Appendix~\ref{app:encoder}).

\subsection{Render-and-Refine Verification and Gated Precision Alignment}
\label{sec:verify}
Two pose hypotheses can agree equally well on sparse point matches while
disagreeing sharply across the rest of the object. Rendering each
candidate in every active view exposes these global differences
directly. We pool local image evidence at projected surface samples and
run three iterative render-and-refine rounds that predict correspondence
corrections and precision weights at progressively tighter pixel
tolerances. To prevent noisy depth discontinuities from corrupting
updates, corrected depth observations are checked for smoothness and
geometric consistency with the projected surface before being accepted;
otherwise the solver falls back to prior valid 3D measurements or
calibrated ray constraints (Appendix~\ref{app:encoder}).

Even the best pose for a given mask may correspond to a false detection
if the mask belongs to another object. We therefore separate intra-mask
hypothesis ranking from cross-mask detection confidence. Joint verification filters out infeasible hypotheses and suppresses
symmetry-equivalent duplicates before the neural ranker compares
rendered silhouettes, contours, and depth against the observations,
pooling patch features per view and attending across surviving
candidates via their relative 6D geometry. The highest valid ranking
logit selects the network's top pose, while detection confidence
averages predicted probabilities of meeting surface and projection error
thresholds.

When a pose is already close to the truth, contour and depth residuals
can remove sub-millimeter errors, yet nearby occluder edges can also
pull the estimate off target. We therefore guard the final alignment
step, applying six weighted Gauss--Newton updates to up to four
top-ranked candidates without altering their ranking. Letting
$J_e,J_d$ be the stacked contour and depth Jacobians, $r_e,r_d$ their
target residuals, and $W_e,W_d$ their diagonal weights, with
$H_j=J_j^\top W_jJ_j$ and $b_j=J_j^\top W_jr_j$, each step solves
\begin{equation}
 (H_e+\alpha H_d+\lambda I)\,\delta=b_e+\alpha b_d.
\end{equation}
where $\alpha$ balances contour and depth normal matrices and $\lambda$
damps weakly constrained directions. After bounded exponential-map
rotation and translation updates, a refined pose replaces its starting
pose only if it passes validity and motion checks, retains observational
or independent verification support, and clears a learned acceptance
gate; otherwise that candidate keeps its pre-refinement pose
(Appendix~\ref{app:encoder}).

\subsection{Multi-View Instance Association, Registration, and Modes}
\label{sec:scene-engine}
Cluttered bins and tabletops often contain multiple identical copies of
the same CAD model, so CAD identity alone does not establish instance
identity across cameras. We use camera geometry both before and after
network inference. Across 2--8 calibrated views, masks sharing a
candidate CAD ID are grouped by checking whether their viewing rays
converge near a common 3D center $q$. For a unit ray $d_v$ from camera
origin $o_v$, the transverse residual is $(I-d_vd_v^\top)(q-o_v)$; we
check centers against mask extent, CAD diameter $D$, and available
depth priors for nearly parallel rays, then jointly estimate one pose
from the associated crops.

To balance accuracy and throughput from the same checkpoint, the
inference engine offers two operating modes (Fig.~\ref{fig:model}(e)).
Standard mode estimates poses independently in each camera alongside a
joint multi-view solver that verifies projected contours and available
depth across views, retrying ambiguous groups at a second crop
orientation when needed; for unregistered static scenes, Standard also
estimates camera motion from shared object landmarks while keeping
unregistered views in their local frames. Fast mode runs a single
forward pass per associated group at one orientation (fitting unused
masks individually) before refining and selecting poses with contour and
available depth evidence. Both modes can rerank candidates, hold
supplied extrinsics fixed, and report calibrated rig poses in the first
camera's frame (camera 0 in the SDK).

Separating cross-view association from cross-view recovery matters
whenever occlusion causes an upstream detector to miss an object in one
view. With registered cameras, projecting a verified 3D pose from one
view into a neighboring frame allows the solver to recover that missed
detection rather than discarding it for lacking a second mask
(Section~\ref{sec:views}).

\section{Training Data}
\label{sec:training-data}
Generalizing zero-shot to unseen industrial and household objects
requires broad diversity in shape, texture, lighting, and occlusion.
Subtle orientation cues, such as a small recess on a nearly cylindrical
part, may be hidden from one camera yet clearly visible from another.
Our data engine therefore combines large-scale procedural CAD synthesis,
physically simulated clutter, high-resolution multi-view rendering, and
verified real-world observations.

\subsection{Procedural CAD Synthesis and Ambiguity Hardening}
We generate our primary asset pool via constructive solid geometry
across 28 parametric part families (brackets, cranks, nozzles, housings,
and related geometries), randomizing dimensions, feature positions,
per-axis scaling, and canonical mesh frames. Geometric checks discard degenerate
volumes, overly thin parts, and near-symmetric solids whose orientation
cannot be resolved under half-turns, yielding over one million distinct
CAD models (1,031,576 meshes and 1,679,954 scene instances).

Because strict geometric filtering naturally favors compact, easily
distinguishable parts, we supplement this pool with 1,024 targeted
designs across 40 subtypes covering difficult edge cases: nearly
symmetric flanges and sleeves with a recess on one side only, parts with
fixed object-space textures, thin or elongated parts, and open
containers. To broaden geometric and appearance diversity further, we
also render external engineering meshes and 3D scans from CADFS (2,048),
OO3D (2,649), project assemblies, LDraw, IndustryShapes, and
GraspClutter6D while retaining surface colors and UV textures where
available.

\subsection{Multi-View Simulation and Real-World Grounding}
\begin{figure}[!htb]
\centering
\includegraphics[width=\linewidth]{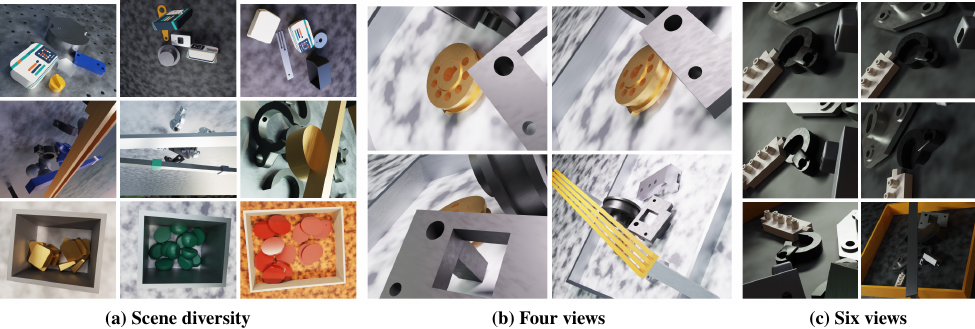}
\caption{\textbf{Synthetic scene generation.} (a) Marked parts, occluding
fixtures and dense piles, from top to bottom. (b, c) Calibrated cameras
reveal different portions of the same gold disc and dark curved part,
respectively. Views follow camera order from left to right, then top to bottom.}
\label{fig:synth}
\end{figure}

Each standard synthetic scene places four to ten objects (mixing
distinct CADs and repeated identical copies) under four, six, or eight
calibrated cameras in both freely sampled and physically settled
arrangements.
Static world-space fixtures (rails, tubes, slotted plates, and clamps)
create viewpoint-dependent occlusions across cameras
(Fig.~\ref{fig:synth}). To reproduce dense bin picking, where identical
parts occlude one another while offering deceptive local matches, we
drop compact parts into four-walled containers using convex collision
hulls and render the full original triangle meshes at the settled poses
so concave details such as holes remain intact.

All cameras in a scene share physically consistent materials and
lighting across six illumination setups (including diffuse, twin-strip,
grazing, hard key, and rim lighting) spanning rough, brushed, and glossy
surfaces. Scenes are path-traced in Blender across five high full-frame
resolutions from $1152\times960$ up to $2304\times2048$, pairing clean
frames with simulated camera noise, exposure shifts, vignetting,
defocus, and bloom. Clean optical-axis depth is always preserved for
supervision even when sensor inputs are perturbed.

To ground sim-to-real transfer, we incorporate public real and benchmark
observations from DIMO, IndustryShapes, and
GraspClutter6D~\cite{dimo,industry,grasp} (Table~\ref{tab:observations}).
Every synthetic and real instance-view passes automated geometric
verification checking visible area, silhouette alignment, 3D depth
consistency against the transformed CAD mesh, and multi-view camera
agreement. To guard against data leakage across traceable training
assets, we audited the full indexed procedural inventory (1,269,583
meshes across all shards, from which the training pool above was drawn)
and 18,197 auxiliary source meshes against all 150 deduplicated
BOP-Classic-Core and BOP-Industrial test meshes using SHA-256 digests,
quantized 1\,$\mu$m edge-length fingerprints, and ICP alignment across
5,930 geometric nearest-neighbor candidates, finding no exact mesh
duplicates; pixel-digest checks across 3,871 Classic test images against
our real training sources and 1,665,192 indexed procedural renders
likewise found no overlap. Exact generation parameters, rendering settings, and
verification thresholds are documented in Appendix~\ref{app:data}.

\begin{table}[!htb]
\centering\small
\caption{Accepted public observations. An instance-view is one annotated
object instance observed by one camera. Re-renderings are counted separately.}
\label{tab:observations}
\begin{tabular}{lrrrl}
\toprule
Source & Scenes or sequences & Frames & Instance-views & Input\\
\midrule
DIMO D415 & 277 & 2,558 & 10,684 & RGB-D\\
IndustryShapes, real & 12 & 497 & 528 & RGB-D\\
IndustryShapes, synthetic & 1 & 820 & 820 & RGB\\
GraspClutter6D & 6 & 233 & 785 & RGB-D\\
\bottomrule
\end{tabular}
\end{table}

\section{Training Procedure}
\subsection{Unified Multi-Modal, Multi-Resolution Curriculum}
Each training sample pairs a candidate CAD mesh with one physical
instance observed by 1 to 8 calibrated cameras. To train cross-view
occlusion recovery, heavily occluded samples designate a reference view
with low visibility paired with auxiliary views that expose more of the
object, encouraging the matcher to borrow evidence across cameras. Over
training, we gradually increase the share of heavily occluded references
from 5\% up to 25\% in the final stage (Table~\ref{tab:mix}).

\begin{table}[!htb]
\centering\small
\caption{\textbf{Sampling at steps 68,001--70,200.} Each block counts the
same 158,400 examples, including incorrect CAD identities. View counts
refer to the requested bundle before camera dropout.}
\label{tab:mix}
\begin{tabular}{lr@{\hspace{25pt}}lr}
\toprule
Source & Examples & Observation & Examples\\
\midrule
Ordinary synthetic scenes &115,401& Single RGB &21,600\\
Synthetic bin scenes &32,149& Single RGB-D &57,600\\
Auxiliary renders &7,770& Multi RGB &36,000\\
DIMO D415 &968& Multi RGB-D &43,200\\
IndustryShapes, real &792& &\\
IndustryShapes, synthetic &528& &\\
GraspClutter6D &792& &\\
\midrule
Crop side (pixels) & Examples & Cameras & Examples\\
\midrule
256 &44,352& 1 &79,200\\
384 &89,304& 2 &39,648\\
512 &22,176& 3 &6,336\\
768 &2,112& 4 &31,680\\
1,024 &456& 6 &1,056\\
 & & 8 &480\\
\bottomrule
\end{tabular}
\end{table}

To keep one single checkpoint balanced across modalities, camera counts,
and native resolutions, sampling is structured over 50-update windows
covering single-view RGB, single-view RGB-D, multi-view RGB, and
multi-view RGB-D across all five crop sizes ($256$--$1024$ pixels) and
1--8 cameras. Across modalities, a large fraction of crops are also
converted to grayscale so monochrome industrial cameras require no
separate model.

\subsection{Robustness to Imperfect Masks, Depth, and Candidate IDs}
Upstream 2D detectors inevitably produce noisy mask boundaries,
occasional mask swaps with neighboring instances, missing views, and
false-positive CAD labels. We simulate all of these failure modes during
training: mixing clean masks with box-prompted segmenter predictions and
boundary perturbations, occasionally substituting a neighboring mask in
one view or dropping a camera, and pairing observations with incorrect
candidate meshes. Separate supervision heads for per-camera usability and
object identity allow valid views to rescue a corrupted camera while
still rejecting wrong CADs.

Depth inputs undergo realistic disparity noise, random dropouts, global
bias, and edge artifacts, while keeping clean depth for visibility
supervision. To prevent overfitting to fixed surface discretizations, we
also apply topology-preserving reciprocal swaps among nearby surface
anchors consistently across all views. Under each valid object symmetry
$G$, a surface point $X_i$ projected via $C_v T_{\rm gt}G\bar X_i$ is
supervised as a positive match when it falls inside a valid visible mask
and agrees with clean depth within
\begin{equation}
 |z-z_{\rm gt}|\leq 0.0015+0.01D+\min(z/f_x,0.02D).
\end{equation}
where $f_x$ is the crop focal length in pixels and lengths are in
meters. Confirmed occlusions and mismatched views receive unmatched
targets, while depth holes and mask-corrupted regions are ignored.
Detailed augmentation schedules and counts are given in
Appendix~\ref{app:data}.

\subsection{Symmetry-Consistent Correspondence and Dual-Branch Supervision}
Because an object symmetry moves multiple surface anchors together,
picking the best symmetry independently per anchor can reward match
combinations that no rigid pose can realize. We therefore evaluate all
anchors across all cameras under one shared symmetry $G$ at a time,
combining bidirectional matching, visibility, and multi-stride peak
losses into
\begin{align}
 C_G={}&L_{\rm fwd}+L_{\rm rev}+0.25L_{\rm vis}
       +0.4L_4+0.6L_2 \nonumber\\
      &+0.2(L_{\rm inlier}+L_{\rm cov})+
        0.3(L_{\rm depth}+L_{\rm cross}),
\end{align}
where $L_4$ and $L_2$ supervise local searches at strides four and two,
paired with peak reliability, Student-$t$ subpixel covariance, depth
agreement, and cross-view dispersion terms. Marginalizing uniformly over
the valid symmetry group $\mathcal S$ gives
\begin{equation}
 L_{\rm match}=-0.1\log\left(\frac{1}{|\mathcal S|}
 \sum_{G\in\mathcal S}\exp(-C_G/0.1)\right)
 +0.4L_{\rm mono}+0.3L_{\rm camera},
\end{equation}
together with monocular range and camera usability losses.

Each pose hypothesis $h$ is likewise evaluated under a single consistent
symmetry $G$. Letting $e_G$ and $m_G$ be the mean and maximum surface
displacements (in meters), $p_G$ the maximum projection error in the
reference image scaled to width 640, and $\ell(x)=\log(1+x)$, the
geometric cost is
\begin{equation}
 g_h=\min_{G\in\mathcal S}\left[
 \ell\left(\frac{e_G}{0.03D}\right)+
 0.25\ell\left(\frac{m_G}{0.1D}\right)+
 0.25\ell\left(\frac{m_G}{0.010}\right)+
 0.5\ell\left(\frac{p_G}{10}\right)\right].
\end{equation}
Diameter-relative terms keep errors comparable across object sizes,
while the absolute term ensures a 10\,mm error remains costly even on
large parts.

Because learned queries and geometric grouping compete to explain the
same observation, supervising only the best overall hypothesis would
starve the losing branch of gradients. Within any nonempty set $S$ of
valid hypotheses, we combine best-of-$S$ loss with the set mean,
\begin{equation}
 F(S)=0.75\min_{h\in S}g_h+\frac{0.25}{|S|}\sum_{h\in S}g_h.
\end{equation}
and apply $F$ both to the union $A\cup B$ and separately to each
nonempty branch in $\mathcal B$:
\begin{equation}
 L_{\rm set}=0.75F(A\cup B)+
 \frac{0.25}{|\mathcal B|}\sum_{S\in\mathcal B}F(S).
\end{equation}
This objective supervises both initial proposals and post-refinement
poses, while an auxiliary warm-up path refines perturbed ground-truth
poses early in training (Appendix~\ref{app:optim}). Supervising both trial and retained poses at each refinement round, and
penalizing error increases, ensures that even rejected updates provide
gradients.

\subsection{Hit-Set Ranking and Calibrated Detection Confidence}
\label{sec:rank}
Under maximum symmetry-aware surface and projection distances (MSSD and
MSPD), several candidates in one pass may satisfy both
$\mathrm{MSSD}<0.1D$ and $\mathrm{MSPD}<10$ pixels. Letting $\mathcal H$
denote these hits among valid candidates $\mathcal K$, when $\mathcal H$
is nonempty we train the neural ranker to concentrate probability on the
hit set by minimizing
\begin{equation}
 L_{\rm hit}=-\log\frac{\sum_{h\in\mathcal H}\exp r_h}
 {\sum_{h\in\mathcal K}\exp r_h},
\end{equation}
where $r_h$ is the ranking logit. Within $\mathcal H$, a pairwise term
favors tighter surface alignment, reprojection, and visible-surface
agreement. To calibrate detection scores across masks, we supervise hit
probabilities over ten thresholds each for relative surface error
($0.05D$ steps), absolute surface error (2\,mm steps), and reprojection
error (5-pixel steps), assigning negative targets to wrong meshes.

These objectives cover complementary errors: the hit-set loss avoids
penalizing equally valid interpretations under partial visibility,
pairwise margins sharpen close decisions toward sub-millimeter
accuracy, and the precision acceptance head learns directly from each
candidate's before-vs.-after error change even when a trial update is
rejected (Appendix~\ref{app:optim}).

We train the 853M-parameter network for 70,200 AdamW updates (4,702,400
examples in total), progressively unfreezing DINOv3 from the last four
blocks to the full backbone and introducing the neural ranker and gated
alignment head once both proposal branches generate strong competing
hypotheses. Full optimization details are provided in
Appendix~\ref{app:optim}.

\newenvironment{scoretable}{%
  \par\addvspace{10pt}\noindent\begin{minipage}{\linewidth}
  \centering\footnotesize\setlength{\tabcolsep}{3.5pt}
  \renewcommand{\arraystretch}{1.08}
  \captionsetup{type=table,position=top,skip=5pt,font=small,labelfont=bf}
}{\end{minipage}\par\addvspace{10pt}}
\newcommand{\boardapRGB}{%
\begin{scoretable}
\caption{\textbf{BOP-Classic-Core, RGB detection.} Top ten by AP as of 27 December 2026 (ties at three decimals; bold marks column maxima). SV/MV denote single-/multi-view inference. Default uses CNOS-FastSAM masks. Multi 2D combines SPOT, CNOS, MUSE, and NIDS. Our RGB pipeline uses frozen DA3METRIC-LARGE with both.}
\label{tab:apRGB}
\begin{tabular*}{\linewidth}{@{\extracolsep{\fill}}clrrrrrrrr@{}}
\toprule
Rank & Method & AP & LM-O & T-LESS & TUD-L & IC-BIN & ITODD & HB & YCB-V\\
\midrule
1 & \textbf{Auto-6DPose (MV, Multi 2D)} & \textbf{0.801} & \textbf{0.771} & \textbf{0.938} & 0.801 & \textbf{0.726} & 0.618 & \textbf{0.928} & \textbf{0.828}\\
2 & \textbf{Auto-6DPose (MV, Default)} & 0.726 & 0.719 & 0.869 & 0.721 & 0.565 & 0.480 & 0.916 & 0.811\\
3 & \textbf{Auto-6DPose (SV, Multi 2D)} & 0.723 & 0.689 & 0.821 & 0.802 & 0.519 & 0.617 & 0.813 & 0.801\\
4 & Metric6D (SV) & 0.722 & 0.731 & 0.739 & \textbf{0.851} & 0.612 & 0.575 & 0.840 & 0.704\\
5 & 3PTv2 & 0.702 & 0.664 & 0.684 & 0.780 & 0.493 & \textbf{0.860} & 0.772 & 0.661\\
6 & 3PT-Pose & 0.689 & 0.642 & 0.775 & 0.718 & 0.371 & 0.844 & 0.796 & 0.675\\
7 & Co-op (F3DT2D, 5) & 0.606 & 0.637 & 0.616 & 0.658 & 0.467 & 0.504 & 0.732 & 0.626\\
8 & Co-op (CNOS, 1) & 0.577 & 0.615 & 0.588 & 0.641 & 0.409 & 0.465 & 0.727 & 0.592\\
9 & GigaPose + GenFlow (5) & 0.575 & 0.597 & 0.565 & 0.688 & 0.439 & 0.425 & 0.707 & 0.607\\
10 & Co-op (CNOS, 5) & 0.573 & 0.612 & 0.590 & 0.619 & 0.391 & 0.483 & 0.723 & 0.591\\
\bottomrule
\end{tabular*}
\end{scoretable}}
\newcommand{\boardapRGBD}{%
\begin{scoretable}
\caption{\textbf{BOP-Classic-Core, RGB-D detection.} Top ten by AP. Multi 2D (RGB-D) combines SPOT, CNOS, MUSE, NIDS, SAM-6D, Noctis, and CLoN. Every Auto-6DPose entry across Tables~\ref{tab:apRGB}--\ref{tab:arDefault} shares the same 853M-parameter checkpoint without per-object or per-dataset fine-tuning.}
\label{tab:apRGBD}
\begin{tabular*}{\linewidth}{@{\extracolsep{\fill}}clrrrrrrrr@{}}
\toprule
Rank & Method & AP & LM-O & T-LESS & TUD-L & IC-BIN & ITODD & HB & YCB-V\\
\midrule
1 & \textbf{Auto-6DPose (MV, Multi 2D)} & \textbf{0.922} & \textbf{0.861} & 0.935 & \textbf{0.988} & \textbf{0.848} & \textbf{0.879} & 0.975 & \textbf{0.972}\\
2 & PoseLoop-Zero-MV & 0.910 & 0.841 & \textbf{0.962} & 0.982 & \textbf{0.848} & 0.802 & \textbf{0.983} & 0.950\\
3 & \textbf{Auto-6DPose (MV, Default)} & 0.885 & 0.842 & 0.913 & 0.946 & 0.822 & 0.731 & 0.973 & 0.970\\
4 & \textbf{Auto-6DPose (SV, Multi 2D)} & 0.872 & 0.824 & 0.862 & \textbf{0.988} & 0.741 & 0.872 & 0.891 & 0.925\\
5 & CIPE-6D++ & 0.860 & 0.809 & 0.837 & 0.982 & 0.765 & 0.823 & 0.894 & 0.908\\
6 & FRTPose-WAPR.v2 (Multi) & 0.856 & 0.820 & 0.831 & 0.978 & 0.759 & 0.790 & 0.896 & 0.918\\
7 & PoseLoop-Zero & 0.855 & 0.801 & 0.853 & 0.982 & 0.753 & 0.801 & 0.897 & 0.901\\
8 & WAPR.v2 (Multi) & 0.853 & 0.807 & 0.825 & 0.987 & 0.750 & 0.822 & 0.887 & 0.896\\
8 & CIPE-6D++-LODO & 0.853 & 0.812 & 0.800 & 0.980 & 0.739 & 0.840 & 0.897 & 0.904\\
10 & FRTPose-WAPR.v2 (Default) & 0.849 & 0.807 & 0.830 & 0.978 & 0.733 & 0.790 & 0.889 & 0.918\\
\bottomrule
\end{tabular*}
\end{scoretable}}
\newcommand{\boardapDefault}{%
\begin{scoretable}
\caption{\textbf{BOP-Classic-Core, RGB-D detection with default detections.} Filtered to leaderboard entries explicitly reporting the benchmark's default CNOS-FastSAM detections.}
\label{tab:apDefault}
\begin{tabular*}{\linewidth}{@{\extracolsep{\fill}}clrrrrrrrr@{}}
\toprule
Rank & Method & AP & LM-O & T-LESS & TUD-L & IC-BIN & ITODD & HB & YCB-V\\
\midrule
1 & \textbf{Auto-6DPose (MV, Default)} & \textbf{0.885} & \textbf{0.842} & \textbf{0.913} & 0.946 & \textbf{0.822} & 0.731 & \textbf{0.973} & \textbf{0.970}\\
2 & FRTPose-WAPR.v2 & 0.849 & 0.807 & 0.830 & \textbf{0.978} & 0.733 & \textbf{0.790} & 0.889 & 0.918\\
3 & FRTPose-WAPR & 0.843 & 0.797 & 0.826 & \textbf{0.978} & 0.721 & 0.782 & 0.883 & 0.918\\
4 & WAPR.v2 & 0.833 & 0.788 & 0.829 & 0.957 & 0.709 & 0.776 & 0.863 & 0.911\\
5 & FRTPose.v1 & 0.818 & 0.793 & 0.769 & 0.946 & 0.712 & 0.770 & 0.875 & 0.861\\
\bottomrule
\end{tabular*}
\end{scoretable}}
\newcommand{\boardindRGBD}{%
\begin{scoretable}
\caption{\textbf{BOP-Industrial, RGB-D detection.} Top ten by AP (zero-shot transfer with the same checkpoint). Our three submissions average 0.814 AP (ITODD-MV submission: 0.826); the BOP summary table lists 0.879 for ITODD-MV (0.832 overall). Both place Auto-6DPose second.}
\label{tab:indRGBD}
\begin{tabular*}{\linewidth}{@{\extracolsep{\fill}}clcrrrr@{}}
\toprule
Rank & Method & Views & AP & IPD & XYZ-IBD & ITODD-MV\\
\midrule
1 & FRTPose-WAPR.v2 (MV) & Multi & \textbf{0.834} & \textbf{0.926} & \textbf{0.744} & \textbf{0.831}\\
2 & \textbf{Auto-6DPose (Multi 2D)} & Multi & 0.814 & 0.893 & 0.724 & 0.826\\
3 & FRTPose-WAPR (MV) & Multi & 0.792 & 0.918 & 0.678 & 0.782\\
4 & FRTPose-WAPR.v2 (Default) & Single & 0.714 & 0.608 & \textbf{0.744} & 0.790\\
5 & FRTPose-WAPR (Default) & Single & 0.680 & 0.583 & 0.674 & 0.782\\
6 & FreeZeV2.2 & Single & 0.617 & 0.439 & 0.636 & 0.775\\
7 & FRTPose-WAPR.v2 (SAM6D/MUSE) & Single & 0.610 & 0.537 & 0.593 & 0.700\\
8 & FRTPose-WAPR (SAM6D/MUSE) & Single & 0.562 & 0.481 & 0.516 & 0.688\\
9 & SAM6D (SAM) & Single & 0.529 & 0.415 & 0.578 & 0.595\\
10 & MatchU & Single & 0.510 & 0.520 & 0.529 & 0.480\\
\bottomrule
\end{tabular*}
\end{scoretable}}
\newcommand{\boardarRGB}{%
\begin{scoretable}
\caption{\textbf{BOP-Classic-Core, RGB localization.} Top ten by AR (recall averaged over VSD, MSSD, and MSPD thresholds with ground-truth object IDs and instance counts). Detector sources and RGB depth support follow Table~\ref{tab:apRGB}.}
\label{tab:arRGB}
\begin{tabular*}{\linewidth}{@{\extracolsep{\fill}}clrrrrrrrr@{}}
\toprule
Rank & Method & AR & LM-O & T-LESS & TUD-L & IC-BIN & ITODD & HB & YCB-V\\
\midrule
1 & \textbf{Auto-6DPose (MV, Multi 2D)} & \textbf{0.781} & \textbf{0.727} & \textbf{0.912} & 0.771 & \textbf{0.721} & \textbf{0.589} & \textbf{0.924} & \textbf{0.824}\\
2 & \textbf{Auto-6DPose (MV, Default)} & 0.724 & 0.676 & 0.823 & 0.696 & 0.646 & 0.495 & 0.920 & 0.815\\
3 & Metric6D (SV) & 0.722 & 0.703 & 0.747 & \textbf{0.828} & 0.635 & 0.564 & 0.871 & 0.707\\
4 & \textbf{Auto-6DPose (SV, Multi 2D)} & 0.711 & 0.659 & 0.795 & 0.771 & 0.529 & 0.587 & 0.837 & 0.800\\
5 & Co-op (F3DT2D, 5) & 0.682 & 0.675 & 0.682 & 0.767 & 0.589 & 0.506 & 0.856 & 0.697\\
6 & Co-op (CNOS, 5) & 0.658 & 0.655 & 0.648 & 0.729 & 0.544 & 0.491 & 0.850 & 0.689\\
7 & Co-op (CNOS, 1) & 0.640 & 0.642 & 0.635 & 0.717 & 0.512 & 0.473 & 0.832 & 0.670\\
8 & GigaPose + GenFlow (5) & 0.605 & 0.631 & 0.582 & 0.664 & 0.498 & 0.453 & 0.756 & 0.652\\
9 & PicoPose + MegaPose (5) & 0.599 & 0.611 & 0.571 & 0.650 & 0.481 & 0.421 & 0.763 & 0.695\\
10 & OPFormer + MegaPose & 0.598 & 0.600 & 0.534 & 0.704 & 0.502 & 0.392 & 0.767 & 0.690\\
\bottomrule
\end{tabular*}
\end{scoretable}}
\newcommand{\boardarRGBD}{%
\begin{scoretable}
\caption{\textbf{BOP-Classic-Core, RGB-D localization.} Top ten by AR. Detector sources match Table~\ref{tab:apRGBD}; ties are broken at three decimals and bold values mark column maxima.}
\label{tab:arRGBD}
\begin{tabular*}{\linewidth}{@{\extracolsep{\fill}}clrrrrrrrr@{}}
\toprule
Rank & Method & AR & LM-O & T-LESS & TUD-L & IC-BIN & ITODD & HB & YCB-V\\
\midrule
1 & \textbf{Auto-6DPose (MV, Multi 2D)} & \textbf{0.894} & \textbf{0.814} & 0.896 & \textbf{0.965} & \textbf{0.820} & \textbf{0.831} & 0.972 & \textbf{0.959}\\
2 & PoseLoop-Zero-MV & 0.883 & 0.798 & \textbf{0.938} & 0.952 & 0.786 & 0.795 & \textbf{0.977} & 0.934\\
3 & \textbf{Auto-6DPose (MV, Default)} & 0.864 & 0.801 & 0.870 & 0.918 & 0.805 & 0.728 & 0.972 & 0.957\\
4 & LingBot-PoseV2 & 0.860 & 0.801 & 0.884 & 0.954 & 0.727 & 0.794 & 0.940 & 0.921\\
5 & \textbf{Auto-6DPose (SV, Multi 2D)} & 0.855 & 0.791 & 0.850 & \textbf{0.965} & 0.726 & 0.825 & 0.919 & 0.912\\
6 & CIPE-6D++-LODO & 0.854 & 0.792 & 0.832 & 0.951 & 0.754 & 0.808 & 0.928 & 0.908\\
7 & CIPE-6D++ & 0.852 & 0.791 & 0.840 & 0.951 & 0.756 & 0.796 & 0.925 & 0.906\\
8 & WAPR.v2 (Multi) & 0.845 & 0.781 & 0.817 & 0.961 & 0.735 & 0.798 & 0.910 & 0.915\\
8 & PoseLoop-Zero & 0.845 & 0.766 & 0.814 & 0.952 & 0.745 & 0.799 & 0.940 & 0.901\\
10 & FRTPose-WAPR.v2 (Multi) & 0.844 & 0.796 & 0.834 & 0.945 & 0.752 & 0.757 & 0.908 & 0.915\\
\bottomrule
\end{tabular*}
\end{scoretable}}
\newcommand{\boardarDefault}{%
\begin{scoretable}
\caption{\textbf{BOP-Classic-Core, RGB-D localization with default detections.} Filtered to leaderboard entries explicitly reporting default detections.}
\label{tab:arDefault}
\begin{tabular*}{\linewidth}{@{\extracolsep{\fill}}clrrrrrrrr@{}}
\toprule
Rank & Method & AR & LM-O & T-LESS & TUD-L & IC-BIN & ITODD & HB & YCB-V\\
\midrule
1 & \textbf{Auto-6DPose (MV, Default)} & \textbf{0.864} & \textbf{0.801} & \textbf{0.870} & 0.918 & \textbf{0.805} & 0.728 & \textbf{0.972} & \textbf{0.957}\\
2 & FRTPose-WAPR.v2 & 0.837 & 0.785 & 0.831 & \textbf{0.945} & 0.729 & 0.756 & 0.903 & 0.913\\
3 & FRTPose-WAPR & 0.834 & 0.777 & 0.826 & \textbf{0.945} & 0.718 & \textbf{0.758} & 0.897 & 0.913\\
4 & WAPR.v2 & 0.824 & 0.768 & 0.826 & 0.924 & 0.707 & 0.743 & 0.891 & 0.911\\
5 & FRTPose.v1 & 0.818 & 0.777 & 0.763 & 0.940 & 0.705 & 0.735 & 0.896 & 0.910\\
6 & FRTPose & 0.777 & 0.783 & 0.714 & 0.922 & 0.590 & 0.618 & 0.896 & 0.913\\
\bottomrule
\end{tabular*}
\end{scoretable}}

\section{Experimental Results}
We evaluate \method{} on the official BOP unseen-object
benchmarks~\cite{bop}, comparing our single 853M-parameter checkpoint
against all published submissions across RGB, grayscale ITODD, RGB-D,
single-view, and multi-view settings. Evaluation protocol details, detector sources, and submission notes are
summarized in each table caption.

\subsection{Zero-Shot 6D Object Detection}
Detection AP measures precision and recall across MSSD and MSPD
thresholds without ground-truth instance counts. Tables~\ref{tab:apRGB}
and~\ref{tab:apRGBD} show that \method{} ranks first on BOP-Classic-Core
in both RGB and RGB-D.

\pairedTables{\boardapRGB}{\boardapRGBD}

On RGB-D (Table~\ref{tab:apRGBD}), \method{} (MV, Multi 2D) reaches
92.2\% AP, outperforming PoseLoop-Zero-MV (91.0\%) by 1.2 points and
CIPE-6D++ (86.0\%) by 6.2 points, while setting column maxima on five of
seven datasets (including 98.8\% on TUD-L, 97.2\% on YCB-V, 87.9\% on
grayscale ITODD, and 86.1\% on LM-O). Even with a single view,
\method{} (SV, Multi 2D) reaches 87.2\% AP, ahead of every prior
single-view RGB-D entry.

The margin widens further on RGB (Table~\ref{tab:apRGB}), where
\method{} (MV, Multi 2D) achieves 80.1\% AP (7.9 points above Metric6D
at 72.2\% and 9.9 points above 3PTv2 at 70.2\%) while winning five of
seven datasets (reaching 93.8\% on T-LESS and 92.8\% on HB). Both our default
multi-view RGB system (72.6\% AP) and our single-view Multi 2D RGB
system (72.3\% AP) also finish ahead of every external RGB method.
Across both modalities, multi-view inference improves Multi 2D AP on six
of seven datasets, led by a 20.7-point jump on IC-BIN RGB (0.519 to
0.726).

To isolate pose estimation from detector ensembling,
Table~\ref{tab:apDefault} restricts comparison to RGB-D methods
explicitly using default detections: \method{} (MV, Default) ranks first
at 88.5\% AP, 3.6 points ahead of FRTPose-WAPR.v2 (84.9\%) and first on
five of seven datasets. On BOP-Industrial RGB-D
(Table~\ref{tab:indRGBD}), the same checkpoint transfers zero-shot to
average 81.4\% AP across IPD, XYZ-IBD, and ITODD-MV, placing second
overall and exceeding the strongest single-view method by 10.0 points.

\boardapDefault
\boardindRGBD
\subsection{Zero-Shot 6D Object Localization}
Tables~\ref{tab:arRGB} and~\ref{tab:arRGBD} report localization AR on
BOP-Classic-Core, where \method{} again ranks first in both modalities.

\boardarRGB
\boardarRGBD

On RGB-D (Table~\ref{tab:arRGBD}), \method{} (MV, Multi 2D) achieves
89.4\% AR, leading PoseLoop-Zero-MV (88.3\%) by 1.1 points and
LingBot-PoseV2 (86.0\%) by 3.4 points, with top scores on five of seven
datasets (including +3.6 on grayscale ITODD and +3.4 on IC-BIN, while
PoseLoop-Zero-MV leads by 4.2 points on T-LESS). Even with default
masks, our multi-view RGB-D system (86.4\% AR) surpasses every
single-view multi-detector baseline.

On RGB (Table~\ref{tab:arRGB}), \method{} (MV, Multi 2D) reaches
78.1\% AR, beating Metric6D (72.2\%) by 5.9 points and Co-op (68.2\%) by
9.9 points across six of seven dataset maxima, while our default
multi-view entry (72.4\% AR) also ranks second overall. Multi-view
fusion yields its largest RGB localization gain on IC-BIN, raising AR by
19.2 points (0.529 to 0.721) even when instance counts are known, via
offline scene registration with automatic single-view fallback. Under
strictly controlled default RGB-D detections (Table~\ref{tab:arDefault}),
\method{} remains first at 86.4\% AR (+2.7 points over FRTPose-WAPR.v2).
Section~\ref{sec:views} isolates cross-view association from occlusion
recovery under a single fixed detector.
\boardarDefault

\section{Ablation Studies}
To isolate the effect of each design choice under fixed weights (step
70,200), we evaluate four aspects of \method{}: generation-time proposal
budget allocation across the two branches, the relative contributions of
multi-view fusion, upstream detectors, and monocular depth, native
high-resolution crop scaling, and the speed--accuracy trade-off between
Standard and Fast modes.

\subsection{Dual-Branch Proposal Budget and Modality Complementarity}
\label{sec:branches}
\begin{figure}[!ht]
\centering
\includegraphics[width=\linewidth]{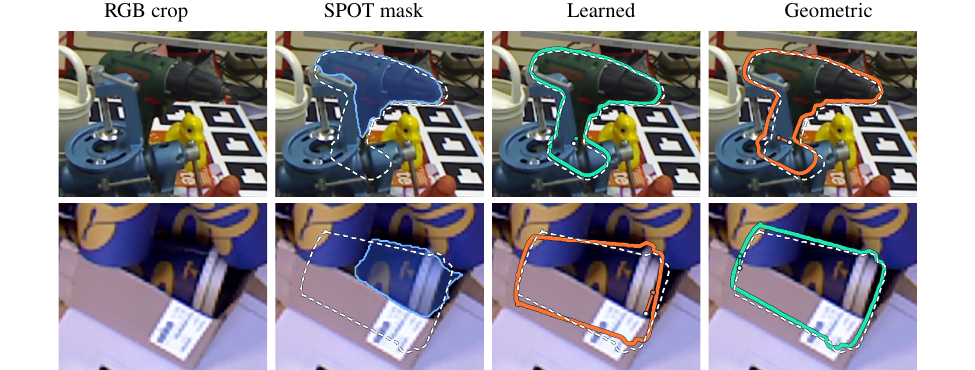}
\caption{\textbf{Complementary proposals.} Only the learned branch
recovers the drill (LM-O RGB, top), and only the geometric branch
recovers the can (IC-BIN RGB-D, bottom). Dashed white outlines mark
ground truth. Solid outlines show each branch's lowest-error candidate
before suppression, in green for a hit and orange for a miss.}
\label{fig:complement}
\end{figure}

Qualitative examples illustrate why neither correspondence search
suffices alone: in Fig.~\ref{fig:complement}, only the learned queries
recover the occluded drill on LM-O RGB, while only geometric grouping
recovers the cluttered can on IC-BIN RGB-D. To test whether mixing both
branches improves proposal generation under a strict generation-time
budget (rather than only post-hoc pruning), we vary the Learned + Geometric
slot split across five ratios (from 100\% learned to 100\% geometric)
before pose fitting on all 200 LM-O frames (2,305 SPOT masks; 1,334
matched targets) and 150 IC-BIN frames (4,279 SPOT masks; 1,630 matched
targets) at $384\times384$.

\begin{table}[!ht]
\centering\small
\caption{\textbf{Generation-time proposal budget and branch complementarity.}
Post-refinement Oracle Recall (\%) on fixed SPOT targets (1,334 on LM-O,
1,630 on IC-BIN; hit requires $\mathrm{MSSD}<0.1D$ and $\mathrm{MSPD}<10$\,px)
across five Learned + Geometric allocations under one orientation (64
generated slots) and two orientations (128 generated slots). The right
columns report exclusive hits per branch under the balanced 32+32 split.}
\label{tab:budget}
\setlength{\tabcolsep}{4pt}
\begin{tabular}{@{}llrrrrrrrr@{}}
\toprule
 & & \multicolumn{5}{c}{Oracle Recall (\%) by Learned + Geometric split} & & \multicolumn{2}{c}{32+32 excl.\ hits}\\
\cmidrule(lr){3-7}\cmidrule(lr){9-10}
Budget & Dataset & 100\% L & 75\% L & 50\% / 50\% & 25\% L & 100\% G & & L-only & G-only\\
\midrule
64 slots & LM-O RGB-D   & 83.06 & 83.13 & 82.68 & \textbf{83.51} & 82.53 & & 201 & 236\\
(1 orient.) & LM-O RGB  & 54.80 & \textbf{56.37} & 55.77 & 54.65 & 46.40 & & 306 & 133\\
 & IC-BIN RGB-D         & 60.74 & 63.62 & 64.42 & \textbf{65.15} & 63.56 & & 175 & 355\\
 & IC-BIN RGB           & 23.19 & \textbf{24.60} & 24.42 & 24.29 & 21.35 & & 125 & 103\\
\midrule
128 slots & LM-O RGB-D  & 84.93 & 85.83 & 86.13 & \textbf{86.36} & 85.23 & & -- & --\\
(2 orient.) & LM-O RGB  & 60.19 & \textbf{62.59} & 62.37 & 61.99 & 55.77 & & -- & --\\
 & IC-BIN RGB-D         & 69.75 & \textbf{73.07} & 72.94 & 72.76 & 70.98 & & -- & --\\
 & IC-BIN RGB           & 30.06 & \textbf{31.96} & 31.84 & 31.23 & 27.79 & & -- & --\\
\bottomrule
\end{tabular}
\end{table}

A mixed allocation achieves the highest post-refinement Oracle Recall
in each setting (Table~\ref{tab:budget}). With a single orientation
and 64 generated slots, the best mixed allocation beats the stronger
pure branch by 0.45 to 1.60 percentage points. At 128 generated slots (two
crop orientations of 64 slots each), the balanced 64+64 split beats both
pure branches in all four settings by 0.90 to 2.17 points, while the
best hybrid split reaches up to 86.36\% on LM-O RGB-D and 73.07\% on
IC-BIN RGB-D.

The sweep also reveals a clear modality specialization. On
RGB, learned queries dominate peak localization and appearance context:
single-orientation Oracle Recall peaks at 48+16 on both datasets, and
under 32+32 the learned branch yields far more exclusive hits on LM-O
RGB (306 vs.\ 133) and IC-BIN RGB (125 vs.\ 103). On RGB-D, metric 3D
distances strengthen geometric grouping: single-orientation recall peaks
at 16+48 on both datasets, and on IC-BIN RGB-D the geometric branch
delivers more than twice as many exclusive hits as learned queries
(355 vs.\ 175). Because \method{} serves both RGB and RGB-D from one
unified checkpoint, a balanced 64+64 single-pass architecture is the
natural compromise, achieving single-pass detection APs of 79.50\% on
LM-O RGB-D, 66.24\% on LM-O RGB, 63.09\% on IC-BIN RGB-D, and 36.10\% on
IC-BIN RGB (with 132 learned-only and 172 geometric-only hits before
suppression on IC-BIN RGB-D). At 64 slots, the 32+32 split on IC-BIN
RGB-D reaches 64.42\% Oracle Recall but 42.33\% top-1 accuracy, leaving
360 covered targets lost during candidate filtering or selection
(Section~\ref{sec:limitations}).

\subsection{Views, Detectors, and Monocular Depth}
\label{sec:views}
A key question for our BOP leaderboard results is how much performance
comes from \method{} and its multi-view solver versus multi-detector
ensembling or optional monocular depth. Table~\ref{tab:factorial} runs a
controlled factorial comparison on LM-O and IC-BIN varying views
(single-view vs.\ full-scene multi-view without test ground-truth
extrinsics), detector source (single-detector SPOT vs.\ Multi 2D), and
modality (RGB vs.\ RGB-D) with the same 384-pixel checkpoint.

\begin{table}[!ht]
\centering\small
\caption{\textbf{Factorial comparison of views, detectors, and modalities.}
Full-split BOP24 detection AP (\%) and BOP19-style localization AR (\%)
at 384 pixels using the same checkpoint without test ground-truth
extrinsics. RGB uses DA3 and RGB-D uses sensor depth. Multi 2D rows use
archived local predictions. RGB multi-view scores differ slightly from
the later BOP results in Tables~\ref{tab:apRGB} and~\ref{tab:arRGB}.
For these rows we disabled CAD recovery only in localization, leaving detection unchanged.
Differences use unrounded scores.}
\label{tab:factorial}
\setlength{\tabcolsep}{4.5pt}
\begin{tabular}{@{}lllrrr@{}}
\toprule
Dataset & Input & 2D Detector & Single-view AP / AR & Multi-view AP / AR & $\Delta$AP / $\Delta$AR\\
\midrule
LM-O & RGB & SPOT & 67.20 / 65.04 & 73.29 / 68.94 & $+6.08$ / $+3.90$\\
     & RGB & Multi 2D & 68.93 / 65.97 & 75.67 / 71.08 & $+6.74$ / $+5.11$\\
     & RGB-D & SPOT & 81.04 / 77.93 & 85.49 / 81.05 & $+4.45$ / $+3.12$\\
     & RGB-D & Multi 2D & 82.41 / 79.09 & 86.09 / 81.41 & $+3.69$ / $+2.31$\\
\midrule
IC-BIN & RGB & SPOT & 49.61 / 51.09 & 72.18 / 71.95 & $+22.57$ / $+20.86$\\
       & RGB & Multi 2D & 51.75 / 52.62 & 72.89 / 72.64 & $+21.14$ / $+20.02$\\
       & RGB-D & SPOT & 73.10 / 72.08 & \textbf{85.19} / \textbf{82.46} & $+12.09$ / $+10.37$\\
       & RGB-D & Multi 2D & 74.08 / 72.55 & 84.77 / 81.98 & $+10.69$ / $+9.43$\\
\bottomrule
\end{tabular}
\end{table}

The gains come primarily from the pose estimator and multi-view
fusion rather than detector ensembling. Using a single off-the-shelf
detector (SPOT), multi-view inference raises AP by 4.45 to 22.57 points
across all four settings, jumping from 49.61\% to 72.18\% on IC-BIN RGB
(+22.57 AP, +20.86 AR) and from 73.10\% to 85.19\% on IC-BIN RGB-D
(+12.09 AP). Under multi-view inference, single-detector SPOT actually
surpasses seven-detector Multi 2D on IC-BIN RGB-D (85.19\% vs.\ 84.77\%)
and stays within 0.60 points on LM-O RGB-D (85.49\% vs.\ 86.09\%) and
0.71 points on IC-BIN RGB (72.18\% vs.\ 72.89\%). Likewise, restricting
RGB-D to the exact same four detectors used by RGB (Shared 4) yields
85.78\% AP on LM-O and 85.07\% on IC-BIN, confirming that the three
additional RGB-D detectors add virtually no margin.

We similarly ablate the optional DA3METRIC-LARGE depth prior in RGB
mode on fixed SPOT masks. Disabling DA3 entirely (while keeping our built-in monocular branch
active) reduces LM-O RGB AP by only 0.54 points in Standard mode (67.20\%
to 66.66\%) and 0.57 points in Fast mode (66.99\% to 66.41\%), isolating
the marginal contribution of the external prior. On
depth-ambiguous IC-BIN, DA3 provides a useful 3.31-point boost in
Standard mode (46.30\% to 49.61\%) and 2.94 points in Fast mode (39.93\%
to 42.87\%).

To separate the two mechanisms behind multi-view gains, namely
cross-view association (combining existing masks across frames) and
cross-view recovery (projecting registered 3D poses to rescue missed
detections), we run a paired five-frame window ablation on fixed SPOT
detections using a 0.30 registration score threshold
(Table~\ref{tab:mvabl}). On heavily
occluded LM-O RGB-D, recovery accounts for 3.85 of the 4.77 AP points
gained over single view (79.86\% to 84.64\%); on cluttered IC-BIN RGB-D,
association alone delivers 4.15 of the 6.71 points (63.96\% to 70.67\%)
by disambiguating repeated parts, with consistent gains in RGB as well
(+3.67 AP on LM-O and +3.96 AP on IC-BIN). Paired 95\% intervals use
2,000 five-frame block resamples on LM-O and all 27 ordered scene
resamples on IC-BIN.

\begin{table}[!ht]
\centering\small
\caption{\textbf{Cross-view recovery with fixed SPOT detections.}
Detection AP (\%) after each step and total gain over single view
in points with paired 95\% intervals.}
\label{tab:mvabl}
\begin{tabular}{@{}llrrrr@{}}
\toprule
Dataset & Input & Single view & + Association & + Recovery & $\Delta$AP [95\% CI]\\
\midrule
LM-O & RGB & 66.33 & 68.23 & \textbf{70.01} & $+3.67\ [2.53,5.13]$\\
     & RGB-D & 79.86 & 80.79 & \textbf{84.64} & $+4.77\ [3.70,6.03]$\\
IC-BIN & RGB & 36.79 & 39.42 & \textbf{40.75} & $+3.96\ [1.77,6.49]$\\
       & RGB-D & 63.96 & 68.11 & \textbf{70.67} & $+6.71\ [6.17,8.05]$\\
\bottomrule
\end{tabular}
\end{table}

\subsection{Native High-Resolution Crop Scaling}
\label{sec:resolution}
The same checkpoint supports five crop resolutions
($256, 384, 512, 768$, and $1024$ pixels) at a fixed 128-slot pose
budget. On low-resolution benchmarks like LM-O and IC-BIN, however, the
median matched mask spans only 80 and 97 pixels along its longer axis;
enlarging such small crops from 384 to 768 pixels only magnifies
existing samples and lowers RGB AP by 1.49 and 3.79 points,
respectively.

To evaluate high-resolution crops where genuine image detail exists, we
test 35 held-out high-resolution synthetic scenes with distinct CAD
models and four calibrated views each. Fixed masks from a perturbed-box
segmenter are held constant across resolutions while resampling crops
directly from the native images, measuring median top-1 MSSD over 4,096
CAD points.

\begin{table}[!ht]
\centering\small
\caption{\textbf{Crop resolution and pose accuracy.} Median top-1 MSSD
(mm, lower is better) over 35 held-out scenes. All views support native
sampling through 768 pixels. At 1024 pixels, 133 of 140 views require
upsampling.}
\label{tab:resolution}
\begin{tabular}{@{}lrrrrr@{}}
\toprule
Crop side (px) & 256 & 384 & 512 & 768 & 1024\\
\midrule
Single-view RGB   & 1.450 & 1.198 & 1.111 & \textbf{0.595} & 0.906\\
Four-view RGB     & 0.723 & 0.678 & \textbf{0.443} & 0.497 & 0.519\\
Single-view RGB-D & 0.650 & 0.487 & 0.527 & 0.526 & \textbf{0.384}\\
Four-view RGB-D   & \textbf{0.371} & 0.607 & 0.438 & 0.396 & 0.434\\
\bottomrule
\end{tabular}
\end{table}

When source imagery preserves fine detail (Table~\ref{tab:resolution}),
higher resolution clearly reduces metric error. Increasing the
crop from 384 to 768 pixels lowers single-view RGB median MSSD by 50.3\%
(from 1.198 to 0.595\,mm, improving 24 of 35 scenes) and lowers
four-view RGB median MSSD by 26.6\% (0.678 to 0.497\,mm, improving 27 of
35 scenes), while four-view RGB achieves its lowest median of 0.443\,mm
at 512 pixels. Under single-view RGB-D, scaling to 1024 pixels reduces
median MSSD to 0.384\,mm. In practice, 384 pixels is a reliable default
for low-resolution inputs, whereas 512--1024 pixels pay off whenever
cameras resolve finer surface geometry.

\subsection{Standard and Fast Operating Modes}
\label{sec:modes}
Both Standard and Fast modes run the same 853M-parameter checkpoint
across all five native resolutions ($256$--$1024$ pixels).
Table~\ref{tab:modes} compares archived full-split SPOT AP at 384 pixels
with paired warm-GPU per-instance latency measured across four fixed
images per dataset (41 masks on LM-O and 92 on IC-BIN). Fast mode runs
at 0.38--0.42\,s per instance across all four settings, cutting runtime
by $3.68\times$ on LM-O RGB-D and $2.09\times$ on LM-O RGB at a modest
cost of 1.05 and 0.22 AP points, respectively. On crowded IC-BIN, Fast
still achieves $2.86\times$ (RGB-D) and $1.99\times$ (RGB) speedups, but
the wider AP drops (8.50 and 6.74 points) reflect the greater value of
Standard's multi-orientation search and verification in heavy bin
clutter.

\begin{table}[!ht]
\centering\small
\caption{\textbf{Standard vs.\ Fast operating modes.} Full-split
detection AP (\%) with SPOT masks at 384 pixels, paired AP difference
with 95\% intervals, and warm per-instance latency (s/inst., total warm
runtime divided by mask count across four fixed frames per dataset: 41
masks on LM-O and 92 on IC-BIN) on one GPU.}
\label{tab:modes}
\setlength{\tabcolsep}{4.5pt}
\begin{tabular}{@{}llrrrrrr@{}}
\toprule
Dataset & Input & Standard AP & Fast AP & $\Delta$AP [95\% CI] & Standard (s/inst.) & Fast (s/inst.) & Speedup\\
\midrule
LM-O & RGB-D & 81.04 & 79.99 & $-1.05\ [-1.50,-0.50]$ & 1.40 & 0.38 & $3.68\times$\\
     & RGB   & 67.20 & 66.99 & $-0.22\ [-0.80,+0.28]$ & 0.82 & 0.39 & $2.09\times$\\
IC-BIN & RGB-D & 73.10 & 64.61 & $-8.50\ [-11.58,-4.53]$ & 1.14 & 0.40 & $2.86\times$\\
       & RGB   & 49.61 & 42.87 & $-6.74\ [-8.37,-5.24]$ & 0.84 & 0.42 & $1.99\times$\\
\bottomrule
\end{tabular}
\end{table}

\section{Limitations and Future Work}
\label{sec:limitations}
To diagnose where accuracy is still lost, our single-pass evaluation on
LM-O and IC-BIN separates targets that lack any valid proposal from
those where a correct pose is generated yet fails to finish first
(Table~\ref{tab:bottleneck}).

{\setlength{\intextsep}{\medskipamount}\begin{table}[!ht]
\centering\small
\caption{\textbf{Selection and refinement on single-pass SPOT
masks (384 pixels).} Covered counts matched targets with a correct pose
among all 128 proposals before suppression. Top-1 counts correct
first choices. Lost is the fraction of covered targets missed after
filtering and ranking. For final six-step refinement, AP (\%) compares no refinement,
the gated model, and accepting all valid updates, with rescued /
degraded top-1 counts.}
\label{tab:bottleneck}
\setlength{\tabcolsep}{4.5pt}
\begin{tabular}{@{}llrrrrrrr@{}}
\toprule
 & & \multicolumn{3}{c}{Selection (128 slots)} & \multicolumn{4}{c}{Final refinement (AP / rescued--degraded)}\\
\cmidrule(lr){3-5}\cmidrule(lr){6-9}
Dataset & Input & Covered & Top-1 & Lost & None & Gated & Always & Gated / Always\\
\midrule
LM-O & RGB   & 854   & 457   & 46.5\% & 66.24 & 66.24 & 66.51 & 0--0 / 44--40\\
     & RGB-D & 1,183 & 1,022 & 13.6\% & 79.34 & 79.50 & 79.66 & 23--13 / 53--40\\
IC-BIN & RGB   & 495   & 155   & 68.7\% & 36.10 & 36.10 & 35.47 & 0--0 / 24--47\\
       & RGB-D & 1,184 & 698   & 41.0\% & 62.96 & 63.09 & 62.69 & 28--20 / 59--70\\
\bottomrule
\end{tabular}
\end{table}
}

\paragraph{Proposal coverage and pose selection.}
On IC-BIN RGB-D, the 128 proposals cover 1,184 of 1,630 matched SPOT
targets, yet only 698 end up with a correct top-1 pose, leaving 486
covered targets (41.0\%) lost during candidate filtering and ranking. On
LM-O RGB-D, the corresponding selection gap is 161 of 1,183 covered
targets (13.6\%). Without depth, the gap widens to 397 of 854 on LM-O
(46.5\%) and 340 of 495 on IC-BIN (68.7\%), while raw proposal coverage
also constrains RGB accuracy: on IC-BIN RGB, 1,135 targets lack a
correct proposal altogether, more than three times the number lost at
selection.

\paragraph{Final refinement yields narrow net gains and brittle gating.}
The six-step Gauss--Newton alignment stage exhibits a second limitation.
On RGB-D, gated refinement adds only 0.16 AP on LM-O (23 top-1 targets
rescued vs.\ 13 degraded) and 0.13 AP on IC-BIN (28 rescued vs.\ 20
degraded) over skipping final refinement altogether. Removing the gate
and accepting every valid update raises LM-O RGB-D AP slightly further
(to 79.66\%, 53 rescued vs.\ 40 degraded), but hurts cluttered IC-BIN
RGB-D (dropping to 62.69\%, 59 rescued vs.\ 70 degraded) as adjacent
occluder edges pull local updates off target. On RGB, gated refinement leaves the
top-1 hit status unchanged on both datasets (0 rescued and 0 degraded),
whereas unguarded updates trade modest gains on LM-O (+0.27 AP, 44 rescued vs.\ 40 degraded) against a
clear drop on IC-BIN ($-0.62$ AP, 24 rescued vs.\ 47 degraded). The learned
acceptance head alone performs similarly to accepting all updates,
suggesting that geometric support checks account for much of the
protection against drift.

\paragraph{Future directions.}
\compactparagraph These findings point to three direct priorities for future work. First,
replacing or augmenting the current lightweight ranker with a
higher-capacity, occlusion-aware verifier (combining dense
feature-metric rendering, explicit visibility reasoning, and calibrated
listwise scoring) could narrow the 13.6\%--68.7\%
selection gap without increasing proposal count. Second, fine pose
refinement would benefit from explicitly separating occluder boundaries
from object contours and training a better-calibrated, modality-aware
acceptance gate, allowing RGB refinement to realize positive rescues
without drifting in dense bin clutter. Third, coupling open-vocabulary
2D segmentation more tightly with 6D pose estimation, and letting pose
verification feed back into mask recovery, can lift the recall ceiling
imposed by missed upstream detections.

\section{Conclusion}
We have introduced \method{}, a unified 853M-parameter model for
zero-shot 6D object pose estimation. By combining a shared DINOv3 visual
encoder and camera-aware sensor pyramid with view-shared 3D CAD
features, cross-view correspondence verification, and a dual-branch
128-slot proposal architecture, one checkpoint handles RGB, grayscale, and RGB-D inputs from one to
eight calibrated cameras and native crop sizes from $256\times256$ to
$1024\times1024$ in both Standard and Fast modes, while Standard also
registers uncalibrated static scenes.

Evaluated on the BOP unseen-object benchmarks, \method{} achieves new
state-of-the-art results across all four BOP-Classic-Core detection and
localization leaderboards (92.2\% AP and 89.4\% AR with RGB-D, and
80.1\% AP and 78.1\% AR with RGB), ranks first under default detections
(88.5\% AP / 86.4\% AR RGB-D, 72.6\% AP / 72.4\% AR RGB), and
generalizes zero-shot to BOP-Industrial RGB-D at 81.4\% AP. Controlled
ablations confirm that learned queries and geometric grouping complement
each other across modalities, that single-detector multi-view fusion
drives the bulk of the leaderboard gains, and that native
high-resolution crops cut single-view RGB median MSSD by up to 50.3\%
when fine detail is present. Closing the downstream selection and
occlusion-aware refinement gaps identified in our diagnostics, together
with tighter coupling to open-vocabulary 2D segmentation, represents the
most promising next step.

\clearpage
\appendix
\small
\setlength{\parskip}{2pt}
\section{Network Dimensions and Inference Hyperparameters}
\label{app:encoder}
RGB crops use bilinear interpolation, while masks and depth maps use
nearest-neighbor sampling with a separate validity map for padded
borders. All views observing one instance share one crop side
$S\in\{256,384,512,768,1024\}$. Given a crop $I\in[0,1]^3$ and visible
mask $M$, DINOv3 receives $MI+(1-M)(0.2I+0.36)$ before normalization;
grayscale inputs are replicated across three channels.

\begin{table}[!ht]
\centering\footnotesize
\caption{\textbf{Encoder dimensions.} Arrows denote successive layer
widths. The four pyramid levels are ordered by increasing stride.}
\begin{tabular}{@{}lp{.64\linewidth}@{}}
\toprule
Operation & Parameters and output dimensions\\
\midrule
Sensor input & 3 color channels, mask, rim, relative depth, depth validity and 3 ray coordinates\\
Sensor encoder & Four stride-two stages with 96, 128, 256 and 384 channels, group normalization, SiLU and residual blocks\\
Visual features & Blocks 6, 12, 18 and 24, each projected from 1,024 to 192 channels for the image pyramid\\
Fusion at stride 16 & $4\times192+384=1{,}152$ channels projected to 384 by a $1\times1$ convolution and a residual block\\
Image context & 3 blocks with 12 heads, width 768 and feed-forward width 3,072\\
Monocular conditioning & $276\to192\to128\to193$\\
Surface edge and point MLPs & $10\to128\to256$ and $522\to768\to768$\\
Template projection and gate & $4{,}096\to768$ and $771\to256\to1$\\
\bottomrule
\end{tabular}
\end{table}

The sensor encoder takes $(2I-1)(0.2+0.8M)$ and a mask rim computed as
the local maximum minus minimum of $M$ in a $5\times5$ window.
Normalized depth residuals are clipped to $[-1,1]$, accepting finite
foreground depths above 2\,cm. The monocular range head concatenates two
128-dimensional pooled feature means with 20 statistics of the camera,
mask, and 2,048 CAD samples, predicting 96 gains and 96 biases for the
stride-eight decoder plus a scalar $s$ that adjusts the center depth to
$Z_0\exp(1.4\tanh s)$.

We draw 8,192 area-weighted CAD samples, replace up to 2,048 with
samples near creases, then select 4,096 points. For neighbor $j$ of point $i$, with
$\Delta p=(X_j-X_i)/D$ and $\hat d=\Delta p/\|\Delta p\|$, the edge MLP
ingests $[\Delta p,n_j-n_i,\|\Delta p\|,n_i^\top n_j,n_i^\top\hat d,
n_j^\top\hat d]$, concatenating position, normal, color, and a
color-validity flag with mean- and max-pooled edge features. Sparse
attention groups contain 32 points and alternate between two spatial
Morton orders and an order that also groups normals by octant. Twelve
icosahedral templates are rendered at $160\times160$ with focal length
328 pixels and bounding-box center at depth $2.8D$. Four DINOv3 maps are
concatenated and projected to 768 channels; training cycles through
four-view subsets, while inference aggregates all twelve templates on
$10\times10$ grids.

During bidirectional matching, $8\times8$ image windows shift by four
cells on alternate rounds, and updated 768-channel image tokens are
projected to 256 channels and added to $P_8$. Coarse peak search at
stride eight greedily keeps up to 32 local maxima per anchor with
$3\times3$ non-maximum suppression; a $5\times5$ search at stride four
covers offsets up to eight crop pixels before retaining up to eight
peaks, and stride-two features on an $8\times8$ window (64 pixel
centers) predict subpixel offsets and covariances. Each peak combines
128, 96, and 256 channels from $P_4$, $P_2$, and updated $P_8$ with 32
geometric and confidence attributes (512 to 384 channels via MLP),
processed by five intra-anchor attention blocks, four cross-attention
blocks, and six sparse surface blocks to predict two offsets, three
covariance parameters, and a score adjustment.

Across $V$ views, ray pairs lacking measured source depth are
triangulated when $\sin^2\theta>10^{-5}$ (ray angle $\theta$) and both
estimated ranges exceed 1\,cm; reprojection residual $e$ in pixels adds
$\log(1+(e/3)^2)$ to the compatibility cost. With measured target depth,
the dimensionless residual
$\Delta=(z_{\rm projected}-z_{\rm observed})/(0.025D+0.001)$
(with $z$ and $D$ in meters)
adds $\log(1+\Delta^2)$ weighted by $0.25$ for $\Delta>1$ and one
otherwise. Four ray-attention blocks compare up to $8V$ peaks per
anchor, followed by view/peak pooling and four sparse surface blocks,
yielding $V\times512\times8\times768$ descriptors alongside validity
flags, inlier scores, and camera weights.

In each group of sixteen learned queries, slots 0--3 retain their seeds.
Slots 5, 7, 9 and 11 start ray updates from the seed. Slots 4, 6, 8, 10
and 12--15 may instead use a valid direct linear transform (DLT) or
perspective fit with lower bearing error. The last four prefer valid
metric fits. Ray updates use radii of 32, 12 and 6 crop pixels.
All but the direct seeds then rematch at 4 pixels and update once.
In each of four geometric sampling phases, the reverse search selects
four fixed ranks among the top 10 anchors per cell for 144 cell draws.
For 216 draws, the broad search samples four of the top 96 anchors per
cell using temperature-scaled
$\log p(i\mid j)+0.35\log p(j\mid i)$. Three rounds of support
propagation per group and greedy suppression yield four reverse and
twelve broad groups per phase (64 total). Weighted Procrustes alignment
requires at least six depth-supported anchors and two well-constrained
cross-covariance directions. If at least six cells across the rig have
depth but a view with at least six valid cells has fewer than six depth
measurements, the last 16 geometric slots use bearing-only grouping.

The three render-and-refine iterations use $96\times96$ rasters with
maximum per-axis pixel corrections tightening from 2 to 1 to 0.5 pixels.
A corrected depth must lie on a smooth foreground region within $0.06D$
of both the projected point and the previous depth; otherwise the prior
valid 3D observation is reused with weight $1/(1+\|\Delta p\|^2)$ after
displacement $\Delta p$. Final Gauss--Newton alignment runs on a grid of
side $\min(S,384)$, clips step norm to 0.045, applies
$R\leftarrow\exp([\delta_{1:3}]_\times)R$ and
$u\leftarrow u+D\delta_{4:6}$, and accepts the update per shortlisted
candidate only when validity/motion checks pass, observational or
independent verification holds, and the learned guard logit exceeds
$-1$.

\section{Data Generation, Verification, and Augmentation Details}
\label{app:data}
Procedural CAD generation scales each axis independently by a factor in
$[0.82,1.21]$, draws final diameters $D$ uniformly from 74 to 237\,mm,
and rejects solids whose shortest extent falls below $0.063D$ or whose
90th-percentile nearest-neighbor surface distance after half-turns about
any construction or principal axis falls below $0.035D$. This pipeline
accumulated 1,031,576 eligible CAD models and 1,679,954 scene instances
through step 31,100. The 1,024 targeted designs (four equal groups of
256, including $512\times512$ fixed object-space textures) were
introduced at step 31,608 and all supplied positive multi-scene examples
by step 44,000. Auxiliary rendering additionally included five
IndustryShapes and 97 GraspClutter6D training meshes. On real
GraspClutter6D data we filtered near-duplicate meshes from the
cross-object split and grouped views by sensor model; on the synthetic
IndustryShapes sequence we supplied RGB inputs while rendering depth
supervision within the visible mask from the annotated pose.

Bin-drop simulations reject arrangements with drift, interpenetration
beyond tolerance, missing support chains to the container floor, lack of
stacking, or too few visible targets. Synthetic scenes are rendered with
Blender 4.5.14 (Cycles, OptiX, Open Image Denoise) using 96 samples per
pixel at the two lowest resolutions and 128 at the remaining three, with
up to eight light bounces (at most four diffuse and six glossy). Each
frame stores lossless 8-bit RGB, an instance map, and 16-bit
optical-axis depth in millimeters (zero for missing data). Automated
view verification requires at least 256 visible pixels, at least 10\%
estimated visibility including truncation, at least 99\% of the visible
mask within one pixel of the projected silhouette, and back-projection
errors over up to 320 foreground pixels (to the nearest of 4,096
transformed CAD points) with median at most $0.030D$ and 95th percentile
at most $0.075D$.

Heavily occluded training examples select an untruncated reference view
with at least 256 visible pixels and visibility in $[0.10,0.30)$, paired
with auxiliary cameras showing at least 30\% visibility (preferring
above 50\%). Starting at step 9,810, the scheduled heavily occluded
fraction increased from 5\% toward 20\% via $0.05+0.15(3q^2-2q^3)$ with
$q=\mathrm{clip}((p-0.10)/0.70,0,1)$ over elapsed training fraction
$p$, reaching 39,600 of 158,400 examples (25\%) in the final stage
(where the main renderer supplied 147,550 distinct instances across
84,455 mesh IDs). Across the final 44 windows (3,600 examples per
50-update window), each 11-window cycle mixed single-view RGB,
single-view RGB-D, multi-view RGB, and multi-view RGB-D in the ratio
$1.5:4:2.5:3$, prioritizing repeated parts and subtle orientation cues
within 384-pixel single-view RGB-D examples while preserving fixed
marking colors under template augmentation.

In the final stage, mask and identity corruptions substituted a
neighboring mask in one camera on 3,220 examples, dropped a camera on
1,688 examples (retaining both views in stereo pairs), and assigned an
incorrect mesh on 11,088 examples. Realistic segmentation noise came
from a box-prompted RGB segmenter trained for 2,200 updates on 9,919
crops (falling back to GrabCut or perturbed masks when cropped
predictions were empty or too small). Among the final 100,800 RGB-D
examples, 76,697 used independent depth perturbations, 14,635 shared a
depth bias, 6,916 reprojected a single depth frame, and 2,552 used
measured depth; 57,600 examples were RGB-only, and 35,664 across
modalities were converted to grayscale. Reciprocal surface-anchor swaps
occurred in roughly half of all examples, replacing at most 96 of the
512 anchors while requiring compatible normals, tangent planes, and
undiminished coverage.

\clearpage
\section{Optimization Schedule and Selection Criteria}
\label{app:optim}

We introduce the dual-branch proposals, neural ranker, and gated fine
alignment head in stages (Table~\ref{tab:stages}), starting from
pretrained DINOv3 weights and randomly initialized task layers. Stage 1
updates the last four transformer blocks alongside the task layers. We
use AdamW ($\beta_1=0.9$, $\beta_2=0.95$, weight decay 0.04 on
decay-enabled groups), bfloat16 autocasting, and global gradient norm
clipping at one. For update $k$ (starting at one) and cumulative
training time $t$ in hours, the base learning rate follows
\begin{equation}
 \eta(k,t)=5\times10^{-5}\min(1,k/1000)
 \left[0.55+0.45\cos\left(\pi\min(1,t/72)\right)\right].
\end{equation}
Optimizer moments and elapsed time carry across stages, while newly
added modules start with fresh optimizer states.

\begin{table}[!htb]
\centering\footnotesize
\caption{Training milestones. Each row gives the first update using the
specified change. The last checkpoint is at step 70,200.}
\label{tab:stages}
\begin{tabular}{rl}
\toprule
Step & Change\\
\midrule
1 & Train the task layers and the last four visual blocks.\\
9,810 & Increase the fraction of heavily occluded references over time.\\
25,401 & Expand to 64 learned and 64 geometric proposals.\\
29,101 & Separate assignment supervision from camera gating.\\
44,001 & Recheck measured depth after local correspondence updates.\\
48,001 & Unfreeze the full visual encoder.\\
52,001 & Train the neural ranker across pose hypotheses.\\
56,001 & Add the fine alignment and acceptance heads.\\
59,001 & Balance single-view and multi-view requests in 50-step windows.\\
66,601 & Increase sampling of repeated parts and orientation cues.\\
68,001 & Continue for 44 windows with the same optimizer state.\\
\bottomrule
\end{tabular}
\end{table}

Batch size is 64 examples per update for the first 44,000 steps and 72
for the remaining 26,200 steps (4,702,400 examples in total); in the
final stage, 24 GPUs each accumulate three examples per update across
853,505,529 trainable parameters. The shared network uses 0.6 of the
base rate, scaled by 0.005, 0.01, 0.02, 0.035, and 0.05 on DINOv3 blocks
1--6, 7--12, 13--18, 19--20, and 21--24, respectively. At step 70,200,
learning rates are $3.06\times10^{-6}$ (shared network),
$1.63\times10^{-5}$ (ranker), and $5.09\times10^{-5}$ (fine alignment
head). In the dual-branch loss, $L_{\rm set}$ carries weight 0.45 after
initialization and 1 after the three refinement rounds, pre-fit learned
seeds receive an extra $0.15F$ term, and the auxiliary perturbed-GT
refinement path runs for the first 8,000 steps with weight decaying
linearly from 0.35 to zero.

\subsection{Supervision for Close Decisions and Gated Updates}
The final ranking head adds a bounded residual correction to each logit.
Letting $Q_h$ be the fraction of the 30 error thresholds in
Section~\ref{sec:rank} satisfied by pose $h$ and $m_h$ its
symmetry-aware maximum surface error in millimeters, each correct-mesh
pose receives utility
\begin{equation}
 U_h=0.5\mathbf{1}_{h\in\mathcal H}+0.18 Q_h+
 0.12\mathbf{1}_{m_h<5}+0.20\exp(-m_h/1.5).
\end{equation}
Each pose within 0.015 of the best utility is paired with poses lower by
$\Delta U>0.008$, penalizing ranking margin $\Delta r$ by
$\log(1+\exp(0.6\Delta U-\Delta r))$. Pair weights scale with $\Delta U$
and increase tenfold for competitors within two logit units of the
predicted winner.

For the gated precision head, we combine mean surface error $e$, maximum
surface error $m$, and symmetry-aligned translation error $s$ (in
millimeters) with $\ell(x)=\log(1+x)$ into
\begin{equation}
 P=0.4\ell(e/0.5)+0.35\ell(m)+0.25\ell(s/0.5).
\end{equation}
Given pre-update penalty $P_0$ and post-update penalty $P_1$, the soft
acceptance target $y=\sigma(7(P_0-P_1))$ crosses 0.5 at break-even.
Stopping gradients through $P_0$ and $y$, the loss with acceptance logit
$a$ is
\begin{equation}
 L_{\rm fine}=0.105P_1+0.09\max(0,P_1-P_0-0.01)
 +0.08\,\mathrm{BCE}(\sigma(a),y).
\end{equation}
averaged over valid positive candidates with initial maximum surface
error below $0.15D$, weighting the top-ranked candidate twice.

\end{document}